%% file: april_aigc.tex
\PassOptionsToPackage{table}{xcolor}
\PassOptionsToPackage{pagebackref,breaklinks=true,colorlinks,citecolor=blue,urlcolor=blue,linkcolor=blue,bookmarks=false}{hyperref}
\PassOptionsToPackage{noabbrev,nameinlink,capitalize}{cleveref}

\documentclass[onecolumn,numbers]{april_aigc}


\usepackage{xurl}
\usepackage{amsfonts}
\usepackage{amssymb}
\usepackage{amsmath}
\usepackage{nicefrac}
\usepackage{microtype}
\usepackage{xspace}
\usepackage{fix-cm}

\usepackage{booktabs}
\usepackage{wrapfig}
\usepackage{multicol}
\usepackage{multirow}
\usepackage{makecell}
\usepackage{tabularx}
\usepackage{longtable}
\usepackage{adjustbox}
\usepackage{array}
\usepackage{colortbl}
\usepackage{pifont}
\usepackage{enumitem}
\usepackage[normalem]{ulem}
\usepackage[most]{tcolorbox}

\usepackage{xcolor}
\definecolor{linkcolor}{named}{aprilblue}
\definecolor{urlcolor}{RGB}{255,105,180}
\definecolor{citecolor}{RGB}{66,168,235}
\definecolor{lightgray}{rgb}{0.8, 0.8, 0.8}
\definecolor{darkgreen}{rgb}{0.00, 0.81, 0.78}

\definecolor{gray_tab}{RGB}{220, 220, 220}
\definecolor{blue_tab}{RGB}{227, 240, 251}
\definecolor{oran_tab}{RGB}{252, 242, 237}
\definecolor{whit_tab}{RGB}{255, 255, 255}
\definecolor{green_code}{RGB}{55, 126, 34}
\definecolor{codeblue}{rgb}{0.25,0.5,0.5}
\definecolor{codekw}{rgb}{0.85,0.18,0.50}
\definecolor{sgink}{HTML}{1C2B33}
\definecolor{sgline}{HTML}{5D6B78}
\definecolor{sgpanel}{HTML}{F5F7FA}
\definecolor{sgpanelblue}{HTML}{EAF2FF}
\definecolor{sgpanelgreen}{HTML}{ECF8F2}
\definecolor{sgpanelorange}{HTML}{FFF3E6}
\definecolor{sgblue}{HTML}{0064E0}
\definecolor{sgcyan}{HTML}{0088A9}
\definecolor{sggreen}{HTML}{168A54}
\definecolor{sgorange}{HTML}{D66A00}
\definecolor{sgred}{HTML}{B8322A}
\definecolor{sgpurple}{HTML}{6B5FB5}

\newcolumntype{L}[1]{>{\raggedright\arraybackslash}p{#1}}
\newcolumntype{Y}{>{\raggedright\arraybackslash}X}

\usepackage{algorithm}
\usepackage{algorithmic}
\usepackage{listings}
\usepackage{etoolbox}
\usepackage{tikz}
\usetikzlibrary{arrows.meta,positioning,fit,calc}

\makeatletter
\AfterEndEnvironment{algorithm}{\let\@algcomment\relax}
\AtEndEnvironment{algorithm}{\kern2pt\hrule\relax\vskip3pt\@algcomment}
\let\@algcomment\relax
\newcommand\algcomment[1]{\def\@algcomment{\footnotesize#1}}
\renewcommand\fs@ruled{\def\@fs@cfont{\bfseries}\let\@fs@capt\floatc@ruled
  \def\@fs@pre{\hrule height.8pt depth0pt \kern2pt}%
  \def\@fs@post{}%
  \def\@fs@mid{\kern2pt\hrule\kern2pt}%
  \let\@fs@iftopcapt\iftrue}
\makeatother

\setlist[itemize]{leftmargin=1.4em,itemsep=0.15em,topsep=0.3em}
\setlist[enumerate]{leftmargin=1.6em,itemsep=0.15em,topsep=0.3em}
\AtEndPreamble{
    \crefname{section}{Sec.}{Secs.}
    \Crefname{section}{Section}{Sections}
    \crefname{table}{Tab.}{Tabs.}
    \Crefname{table}{Table}{Tables}
    \crefname{equation}{Eq.}{Eqs.}
    \Crefname{equation}{Equation}{Equations}
    \crefname{figure}{Fig.}{Figs.}
    \Crefname{figure}{Figure}{Figures}
}
\hypersetup{colorlinks=true,linkcolor=linkcolor,urlcolor=urlcolor,citecolor=citecolor}

\DeclareCaptionFormat{custom}{{\color{aprilblue}\sffamily\textbf{#1 #2}} #3}
\titleformat*{\section}{\color{aprilblue}\Large\sffamily\bfseries}
\titleformat*{\subsection}{\color{aprilblue}\large\sffamily\bfseries}
\titleformat*{\subsubsection}{\color{aprilblue}\normalsize\sffamily\bfseries}

\usepackage{fancyhdr}
\newif\ifshowlogo
\showlogotrue
\newcommand{\insertlogo}{%
  \ifshowlogo
    \IfFileExists{assets/april_logo1.png}%
    {\includegraphics[height=0.68cm]{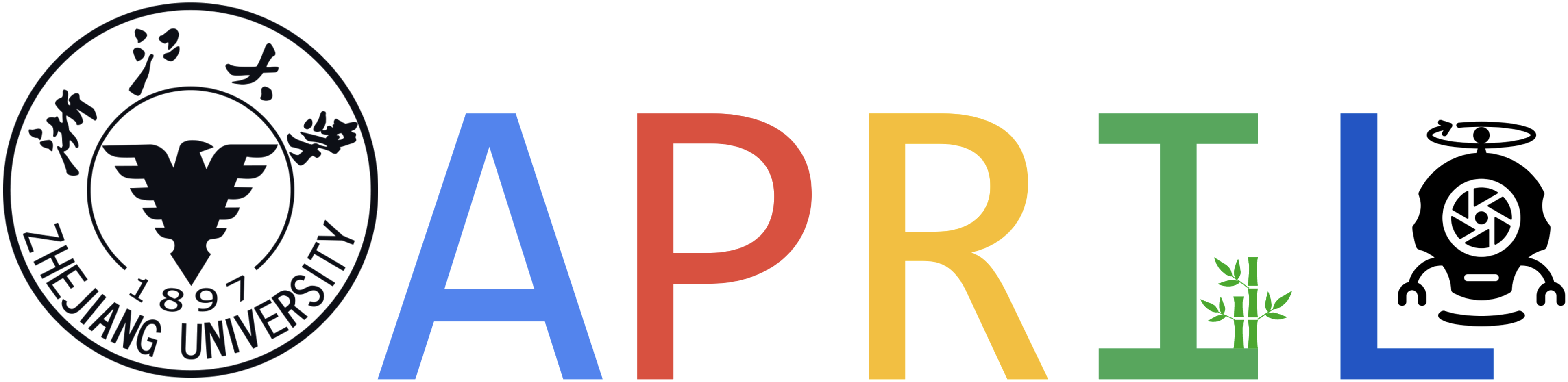}}%
    {}%
  \fi
}
\newif\ifshowtoc
\showtocfalse

\input{paper_macros}

\def\method{MobileMambaV2}

\renewcommand{\title}[1]{\def\titlelist{{\fontsize{20pt}{28pt}\selectfont\sffamily\bfseries #1}}}
\title{{\method}: Scaling Multi-Receptive Visual Mamba Networks}

\author[1]{Shijun Shi}
\author[2]{Moran Li}
\author[1]{Haoyang He}
\author[1]{Yong Liu}
\author[3]{Jason Li}
\author[1,\raisebox{-0.2em}{\includegraphics[height=0.85em]{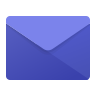}}]{Jiangning Zhang}
\author[4]{Ming-Hsuan~Yang}

\newcommand\affiliationnl[2][]{\addtolist[#1]{#2}{\affiliationlist}{\affiliationformat}{\\}}
\affiliation[1]{Zhejiang University, APRIL Lab}
\affiliation[2]{Huazhong University of Science and Technology}
\affiliationnl[3]{Nanyang Technological University}
\affiliation[4]{University of California, Merced}

\abstract{
Previous research on lightweight models has primarily focused on CNNs and Transformers, while state-space models have recently attracted attention for their linear computational complexity.
However, existing lightweight Mamba-based models often exhibit limited inference throughput despite their low FLOPs.
We present MobileMambaV2, a family of visual backbones that scale from lightweight to larger models.
Our work revisits MobileMamba's Multi-Receptive Field Feature Interaction (MRFFI) module by systematically comparing local and global operators.
The resulting MRFFI2 combines window attention and wavelet-enhanced Mamba2 to capture local interactions and long-range dependencies.
Building on this module, we adopt a joint scaling strategy for network width, depth, and input resolution.
We further investigate DINOv3 feature distillation as an alternative to classification pretraining.
Extensive experiments on image classification, dense prediction, and robotic manipulation demonstrate MobileMambaV2's versatility.
On ImageNet-1K, MobileMambaV2-S6/B1/B4 gain +0.3/+0.3/+0.2$\uparrow$ in Top-1 over their MobileMamba counterparts.
At larger scales, MobileMambaV2-L3 matches ConvNeXt-L at 84.3 Top-1 with 1.68$\times$ the throughput.
When employing DINOv3 distillation, MobileMambaV2-B improves Mask R-CNN bAP by +0.9$\uparrow$ over MobileMamba-B1.
For robotic manipulation on Meta-World, the distilled L1 model reaches a success rate of 85.3, surpassing VMamba-T by +7.8$\uparrow$.
}

\coverdate{\today}
\covercorrespondence{\email{186368@zju.edu.cn}}
\coversourcecode{https://github.com/ssj9596/MobileMambaV2}

\begin{document}
\flushbottom

\maketitle
\thispagestyle{plain}

\ifshowtoc
    \clearpage
    \setcounter{tocdepth}{2}
    \tableofcontents
    \vspace{1cm}
    \clearpage
\fi

\input{sec/1_introduction}
\input{sec/2_related_work}
\input{sec/3_method}
\input{sec/4_experiment}
\input{sec/5_conclusion}

% Bibliography
\bibliography{april_aigc}

\end{document}

%% file: paper_macros.tex
\newcolumntype{C}[1]{>{\centering\arraybackslash}p{#1}}
\definecolor{lgray}{rgb}{0.66, 0.66, 0.66}
\definecolor{ours_tab}{RGB}{200, 227, 245}
\definecolor{v1_tab}{RGB}{200, 227, 245}
\definecolor{lblu_tab}{RGB}{231, 239, 248}
\definecolor{revisionblue}{RGB}{0, 70, 165}

\newsavebox{\aprilboxref}
\newsavebox{\aprilboxtmp}
\newsavebox{\aprilboxcap}
\newlength{\apriltargetht}
\newlength{\aprilcurht}
\newlength{\aprilextrarow}

\makeatletter
\newcommand{\aprilsaveref}[1]{%
  \global\setbox\aprilboxref=\hbox{\color@begingroup\raisebox{\depth}{#1}\color@endgroup}%
}
\makeatother

\newcommand{\aprilmatchht}[3]{%
  \begingroup
  \setlength{\apriltargetht}{#1}%
  \setlength{\extrarowheight}{0pt}%
  \sbox{\aprilboxtmp}{\raisebox{\depth}{#3}}%
  \setlength{\aprilcurht}{\ht\aprilboxtmp}%
  \ifdim\apriltargetht>\aprilcurht
    \setlength{\aprilextrarow}{\dimexpr(\apriltargetht-\aprilcurht)/#2\relax}%
  \else
    \setlength{\aprilextrarow}{0pt}%
  \fi
  \setlength{\extrarowheight}{\aprilextrarow}%
  \resizebox{\linewidth}{\apriltargetht}{\raisebox{\depth}{#3}}%
  \endgroup
}

\newcommand{\aprilpairedcaption}[2][23pt]{%
  \raisebox{\depth}{\parbox[b][#1][t]{\linewidth}{%
    \captionsetup{aboveskip=0pt,belowskip=0pt}%
    #2%
  }}\par\vspace{3.5pt}\nointerlineskip
}

%% file: sec/1_introduction.tex
\section{Introduction}\label{section:intro}

\begin{wrapfigure}{r}{0.49\linewidth}
\vspace{-4pt}
\centering
\includegraphics[width=\linewidth]{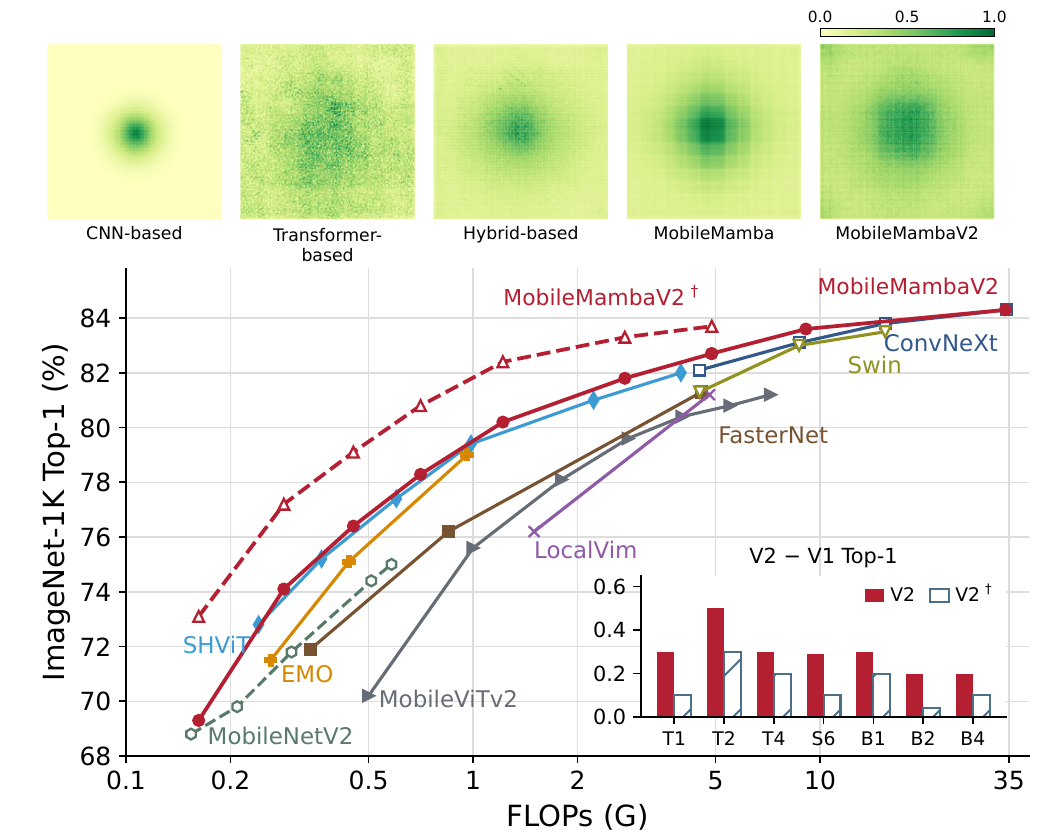}
\vspace{-20pt}
\caption{Top: Visualization of the effective receptive fields (ERFs) for different architectures.
Bottom: Performance vs. FLOPs with recent CNN/Transformer/Mamba-based methods.
The MobileMambaV2 family spans lightweight and larger models.}
\label{fig:motiv}
\vspace{-6pt}
\end{wrapfigure}

The growing demand for visual processing on mobile devices and in resource-constrained environments has motivated extensive research on efficient visual backbones.
Existing lightweight models are primarily based on convolutional neural networks (CNNs) and Vision Transformers (ViTs).
CNN-based MobileNets~\cite{mobilenet,mobilenetv2,mobilenetv3} employ depthwise separable convolutions to reduce computational costs, providing a foundation for subsequent efficient models~\cite{ghostnetv2,fasternet,edgenext,efficientnet,shufflenet}.
Although computationally efficient, these models often exhibit effective receptive fields (ERFs) concentrated in local regions~\cite{erf_luo_related}, limiting direct interactions with distant spatial information, as shown in Fig.~\ref{fig:motiv}. In downstream tasks (Tab.~\ref{table:det_coco_ssdlite}) with high-resolution inputs, CNN-based methods can only achieve improvements by increasing computational load.

Vision Transformers capture long-range dependencies through self-attention and exhibit global ERFs visualized in Fig.~\ref{fig:motiv}.
Efficient Transformer architectures~\cite{efficientformer,efficientformerv2,efficientvit,shvit,mobilevit,mobilevitv2,mobilevitv3} reduce computational costs through simpler structures, lower spatial resolutions, or restricted attention.
Hybrid CNN-ViT models~\cite{emo,mpvit} further combine local inductive biases with global feature modeling.
However, the quadratic computational complexity of global self-attention results in substantial overhead for high-resolution downstream tasks (Tab.~\ref{table:seg_three}).

\begin{wrapfigure}{r}{0.49\linewidth}
% \vspace{-4pt}
\centering
\includegraphics[width=\linewidth]{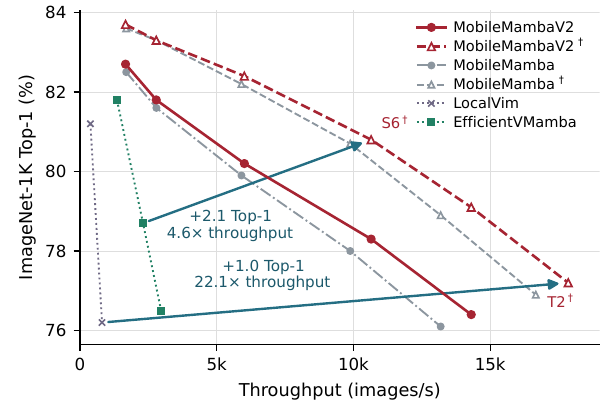}
\vspace{-26pt}
\caption{Accuracy vs. Speed with Mamba-based methods.}
\label{fig:ssm_gain}
\vspace{-5pt}
\end{wrapfigure}

State-space models (SSMs)~\cite{s4,s5,h3,mamba} offer another approach to long-range modeling with linear complexity.
These models have been adapted to visual recognition~\cite{vim,vmamba,msvmamba}, and lightweight Mamba-based backbones~\cite{efficientvmamba} employ efficient scanning strategies to reduce computational costs.
Nevertheless, low FLOPs alone do not ensure fast inference.
In practice, Fig.~\ref{fig:ssm_gain} shows that Mamba backbones can differ substantially in throughput even at similar classification accuracy.
We previously proposed MobileMamba~\cite{mobilemamba}, which incorporates Multi-Receptive Field Feature Interaction (MRFFI) module to improve the accuracy-efficiency trade-off.
However, it remains unclear whether this design can retain its advantages and competitive performance at larger scales.
This motivates us to further optimize MRFFI and investigate its scalability.

\textbf{MobileMambaV2} is a journal extension of MobileMamba~\cite{mobilemamba} with advances in three aspects: feature interaction, model scaling, and representation learning.

\textbf{\textit{First}}, we revisit MRFFI from the perspectives of operator selection and channel allocation (Section~\ref{sec:mrffi2}).
The original MRFFI divides channels into global sequence processing, local convolution, and identity mapping.
On this basis, we ask which operators suit the local and global groups best and how to divide the channel budget between them.

We compare these choices in complete backbones and evaluate both recognition accuracy and measured throughput.
For local interaction, we compare depthwise convolution with window attention.
For global, we examine linear-complexity alternatives, including Mamba variants, RWKV variants, and Gated DeltaNet~\cite{mamba,mamba2,rwkv7,yang2025gated}.
We also adjust the per-stage channel distribution to further improve the trade-off between accuracy and throughput.
These comparisons lead to MRFFI2, which combines window attention with wavelet-enhanced bidirectional Mamba2 within the channel-partitioned block.
At the operator level, we implement Fast Haar Transform for the wavelet path and SSD Kernel Fusion for the Mamba2 branch. As shown in Fig.~\ref{fig:v2_design_trajectory}, these two optimizations together increase throughput by 7.6\% over the original implementation.

\textbf{\textit{Second}}, we study how to scale MobileMamba to larger models in Section~\ref{v2scaling}.
Unlike widely used four-stage backbones such as ConvNeXt, Swin Transformer, and \href{}{VMamba}~\cite{convnext2022,swin,vmamba}, MobileMamba uses a three-stage hierarchy with a lower initial feature resolution.
These differences affect the cost of scaling each stage, which motivates our study of capacity allocation.
Under similar computational budgets, we compare configurations with different stage-wise depths, channel widths, and input resolutions using both classification accuracy and measured throughput.
The resulting MobileMambaV2-L1/L2/L3 retain the three-stage hierarchy and MRFFI2 blocks.
At comparable FLOPs, they achieve competitive ImageNet-1K~\cite{imagenet} accuracy with 1.41/1.39/1.68$\times$ the throughput of ConvNeXt-T/S/L.

\textbf{\textit{Third}}, we investigate DINOv3 feature distillation as an alternative to ImageNet classification pretraining.
Although our three-stage design improves efficiency, its aggressive downsampling can make fine spatial details harder to preserve (Fig.~\ref{fig:dense_features_stages}).
DINOv3~\cite{dinov3} learns high-quality global and dense features through large-scale self-supervised training, making it a strong teacher for representation transfer.
We use these features to supervise MobileMambaV2 at both the image and patch levels~\cite{dinov2}, as detailed in Section~\ref{sec:distill_method}.
Tables~\ref{tab:objdet} and~\ref{table:seg_three} show consistent improvements over supervised pretraining across detection and segmentation frameworks on MS COCO 2017 and ADE20K.
The benefit also extends to robotic manipulation, where the distilled MobileMambaV2-L1 raises the Meta-World success rate from 80.0 to 85.3 over its supervised version, as reported in Table~\ref{tab:metaworld_transfer}.

Extensive experiments demonstrate the effectiveness of MobileMambaV2 in different model scales and visual tasks.
Across the lightweight family, MobileMambaV2 improves ImageNet-1K Top-1 by +0.2 to +0.5$\uparrow$ over the corresponding MobileMamba models.
The larger L-series also achieves competitive accuracy: MobileMambaV2-L1 reaches 82.7 Top-1 at 4.9G FLOPs, and L2 exceeds ConvNeXt-S by +0.5$\uparrow$.
DINOv3 distillation yields strong features for k-NN classification, as shown in Table~\ref{tab:audit_knn}.
At 512$\times$512 resolution, distilled L2/L3 achieve 82.3/82.9 k-NN Top-1 accuracy, exceeding the 81.2/82.5 of DINOv3-pretrained ConvNeXt-B/L with fewer parameters.

This paper extends the conference version in the following four aspects:

\begin{itemize}
\item
We introduce MRFFI2, which combines window attention and wavelet-enhanced bidirectional Mamba2 within MobileMamba's channel-partitioned block.
Additionally, we optimize the wavelet and Mamba2 operators to improve inference efficiency.

\item
We develop a family of larger MobileMambaV2 backbones through an extensive study of three-stage scaling.
The study explores how depth and width are distributed across stages at different input resolutions and computational budgets. The resulting L-series combines competitive ImageNet-1K accuracy with higher throughput than ConvNeXt-T/S/L at similar FLOPs.

\item
We establish DINOv3 feature distillation as an effective pretraining route for MobileMambaV2.
Compared with supervised learning, the distilled models improve performance on object detection, semantic segmentation, and robotic manipulation.

\item
We further conduct extensive experiments on ImageNet and downstream tasks. We open source our MobileMambaV2 for the community.
\end{itemize}

%% file: sec/2_related_work.tex
\section{Related Work}\label{sec:related_work}

\subsection{Lightweight Visual Models}
The most extensively studied lightweight visual networks can be categorized into CNN-based and ViT-based structures.
The CNN-based MobileNets~\cite{mobilenet,mobilenetv2,mobilenetv3} develop depthwise separable filtering and inverted residual bottlenecks, while GhostNets~\cite{ghostnet,ghostnetv2,ghostnetv3} generate additional features through inexpensive transformations.
MobileNetV4~\cite{mobilenetv4} unifies several bottleneck designs in a universal inverted bottleneck search block.
Channel organization offers another route to efficiency: ShuffleNets~\cite{shufflenet,shufflenetv2} exchange information across groups through channel shuffling, whereas FasterNet~\cite{fasternet} applies spatial convolution to only a subset of channels.

Efficient Transformers restrict the spatial or channel scope of attention. EAT~\cite{eat} and EATFormer~\cite{eatformer} pair global attention with local operators.
LeViT~\cite{levit} uses a pyramidal hierarchy with pooling, whereas SwiftFormer~\cite{swiftformer} replaces pairwise attention products with an additive formulation.
EfficientViT~\cite{efficientvit} combines a three-stage hierarchy with cascaded group attention, while SHViT~\cite{shvit} applies single-head attention to a subset of channels.
MobileViTs~\cite{mobilevit,mobilevitv2,mobilevitv3} combine convolutional features with Transformer-based interaction, and EdgeViT~\cite{edgevits} exchanges information between sparse global tokens and their local neighborhoods.
At the block level, EMO~\cite{emo} integrates window attention and depthwise convolution into an inverted residual structure; EMOv2~\cite{emov2} reuses attention projections for neighboring and distant windows.
Architectural choices also affect execution efficiency: EfficientFormer~\cite{efficientformer} uses a dimension-consistent design, EfficientFormerV2~\cite{efficientformerv2} jointly optimizes size and latency, and FastViT~\cite{fastvit} simplifies inference through structural reparameterization~\cite{repvgg}.
MobileMambaV2 builds on MobileMamba's channel partition but assigns attention and state-space processing to separate local and global groups.
Window attention captures local dependencies in one group, while a parallel sequence branch propagates information across the global group's spatial extent.

\subsection{Visual State-Space Models}
State-space models maintain a recurrent hidden state to summarize sequence history, and structured formulations such as S4 and S5~\cite{s4,s5} permit efficient long-sequence processing.
Mamba~\cite{mamba} makes the state-space parameters input-dependent and implements the resulting selective recurrence through a hardware-aware scan.
Mamba2~\cite{mamba2} establishes structured state-space duality and exploits matrix operations for efficient sequence computation.
Visual Mamba models adopt different scanning strategies to organize spatial features into sequences.
Vim~\cite{vim} uses bidirectional processing, and VMamba~\cite{vmamba} aggregates scans along multiple directions.
To preserve local structure, PlainMamba~\cite{plainmamba} adopts a continuous two-dimensional scan, while LocalMamba~\cite{localmamba} rearranges tokens through windowed scans.
EfficientVMamba~\cite{efficientvmamba} reduces scanning costs through skip sampling.
Beyond scan design, MambaVision~\cite{mambavision} uses convolutional blocks in early stages and combines Mamba with attention in later stages.
MobileMamba~\cite{mobilemamba} combines wavelet-enhanced sequence modeling, local convolution, and identity mapping in its channel-partitioned MRFFI module.
In this work, we further investigate local and global operators and their stage-wise channel allocation to improve the trade-off between accuracy and throughput.

\subsection{Knowledge Distillation}
Knowledge distillation supervises a student with a teacher's soft class predictions~\cite{hinton_distillation} or internal representations~\cite{attention_transfer,amradio_related}.
TinyViT~\cite{tinyvit} caches sparsified teacher logits for efficient pretraining.
Beyond matching individual outputs, relational KD~\cite{relational_kd} transfers distances and angles among examples, while similarity-preserving distillation~\cite{similarity_preserving_kd} matches their pairwise activation similarities.
Contrastive representation distillation~\cite{contrastive_rd} instead maximizes a lower bound on the mutual information between teacher and student representations.
SEED~\cite{seed_related} uses cross-entropy to match teacher and student similarity distributions over a queue of image features without class labels.
Feature distillation also enables pretraining with generative models and vision foundation models.
DreamTeacher~\cite{dreamteacher} uses feature regressors to align multi-level student features with those of a generative teacher, combining mean-squared error with attention transfer.
AM-RADIO~\cite{amradio_related} uses teacher-specific projection heads to distill global and spatial representations from multiple vision foundation models.
Its global objective uses cosine distance, while spatial supervision combines cosine and smooth $L_1$ losses.
In this paper, we use a frozen DINOv3 ViT-L/16~\cite{dinov3} as the teacher for MobileMambaV2.
We minimize the KL divergence between the teacher and student similarity distributions at both the image and patch levels.

%% file: sec/3_method.tex
\section{Methodology: \method}\label{section:method}

\subsection{MobileMamba V1}\label{sec:revisit}\label{coarse}

% Start the wrap alongside the section introduction so it fits on this page.
\begin{wrapfigure}[21]{r}{0.49\linewidth}
\centering
\includegraphics[width=\linewidth]{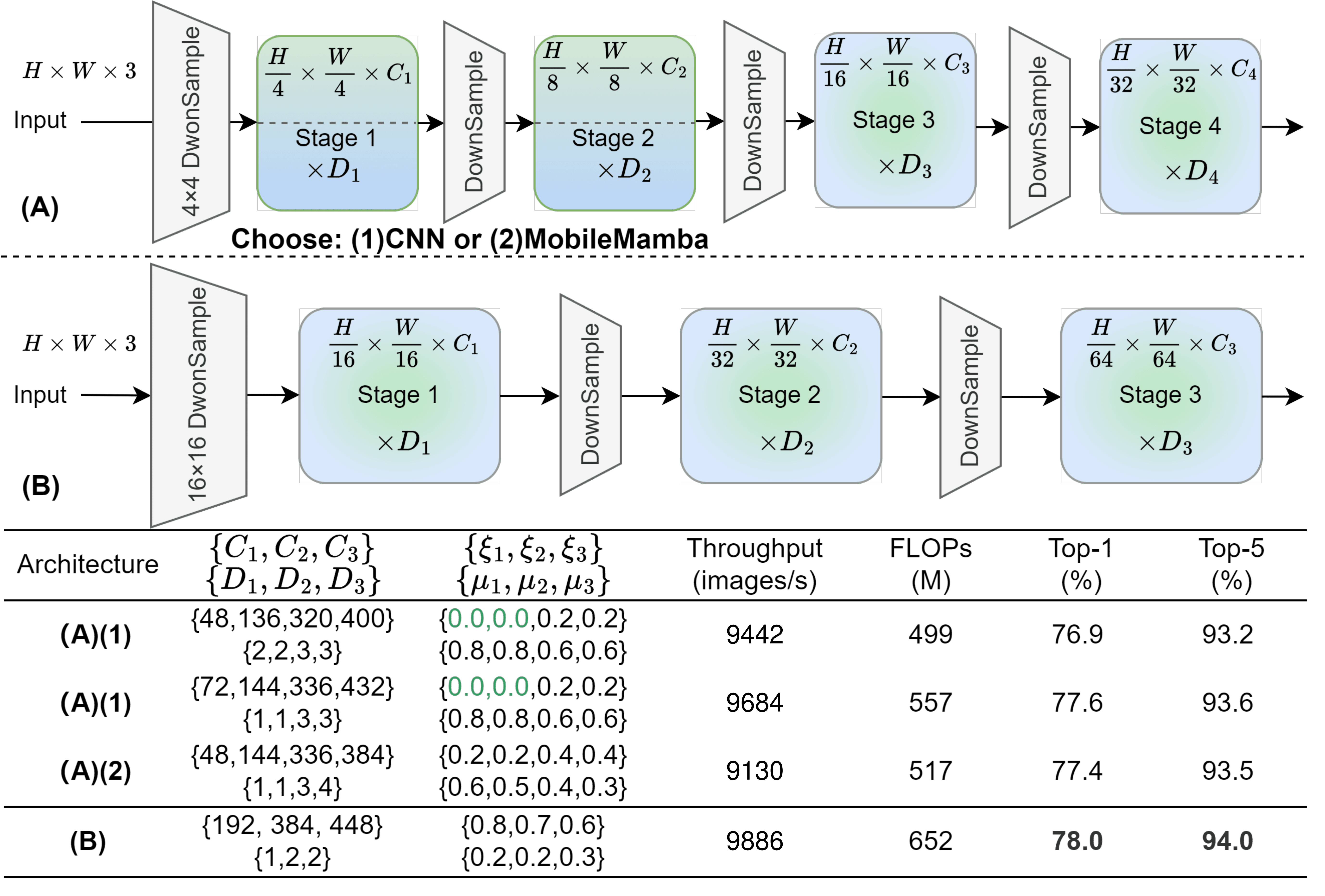}
\caption{\textbf{Coarse-grained design comparison.} (A) illustrates the structure of a commonly used four-stage network, where the first two stages can be configured with either (1) a purely CNN-based structure or (2) the MobileMamba structure. (B) depicts the three-stage network structure employed in this study. The following table presents the model parameters for different structures and the ImageNet-1K Top-1 and Top-5 at equivalent throughput.}
\label{fig:macro}
\end{wrapfigure}

MobileMamba~\cite{mobilemamba} considers architectural efficiency at two scales: the coarse-grained network hierarchy and fine-grained feature interaction within each block.

\subsubsection{Three-stage backbone design}

Most existing networks follow a four-stage framework, as illustrated in Fig.~\ref{fig:macro}(A).
The first downsampling produces an $\frac{H}{4}\times \frac{W}{4}$ feature map, and the final output has spatial dimensions $\frac{H}{32}\times \frac{W}{32}$.
MobileMamba adopts a three-stage network, as shown in Fig.~\ref{fig:macro}(B). The first downsampling reduces the input to $\frac{H}{16}\times \frac{W}{16}$, and the final output has spatial dimensions $\frac{H}{64}\times \frac{W}{64}$.
The larger early feature maps in a four-stage network require more computation and consequently reduce inference speed.
The table below Fig.~\ref{fig:macro} compares the classification results on the ImageNet-1K~\cite{imagenet} dataset for the three-stage network and various four-stage networks under similar throughput conditions.
In the first two experiments, the initial two stages of the four-stage network use a purely CNN architecture, which improves inference speed.
The third experiment employs the MobileMamba blocks across all four stages of the network.
Compared with the most accurate four-stage alternative, the three-stage network achieves faster inference and improves both Top-1 and Top-5 accuracy by +0.4$\uparrow$.

% Finish this page at the comparison paragraph, without trailing heading space.
\pagebreak
\subsubsection{Multi-Receptive Field Feature Interaction}\label{finegrained}
The MRFFI module is placed between symmetric local information perception and an FFN in each MobileMamba block.
It divides the input feature $x^I\in\mathbb{R}^{h\times w\times c}$ into three parts along the channel dimension.
The first part uses a Long-Range Wavelet Transform-Enhanced Mamba (WTE-Mamba) module to extract global features while enhancing fine-grained details such as edge information.
The second part employs Multi-Kernel Depthwise Convolution (MK-DeConv) operations to capture multi-scale receptive fields.
The final part uses identity mapping to reduce feature redundancy and unnecessary computation.

\noindent\textbf{Long-range WTE-Mamba.}
The purpose is to enhance the ability to extract fine-grained information, such as high-frequency edge details, based on global modeling.
Also, the convolution operations~\cite{wct} on the WT feature maps have a larger ERF compared to normal scales and exhibit lower computational complexity.
For the input feature $x^I\in\mathbb{R}^{h\times w\times c}$, the features $x_G^I\in\mathbb{R}^{h\times w\times\xi c}$ are processed through a bidirectional scanning Mamba module to learn global information, with the global channel proportion denoted as $0\leq\xi\leq1$.
\begin{equation}\label{eq:v1_sequence}
\begin{aligned}
x^I_{m1}&=\operatorname{SSM}\!\left(\sigma\!\left(\operatorname{Conv}\!\left(\operatorname{Linear}(x_G^I)[:\xi c]\right)\right)\right),\\
x^I_{m2}&=\sigma\!\left(\operatorname{Linear}(x_G^I)[\xi c:]\right),\\
x^O_m&=\operatorname{Linear}\!\left(x^I_{m1}\otimes x^I_{m2}\right).
\end{aligned}
\end{equation}
Simultaneously, the same feature map undergoes Haar Wavelet transformation to obtain feature representations $x_{wt}^I\in\mathbb{R}^{\frac{h}{2}\times\frac{w}{2}\times4\xi c}$ at different frequency scales.
Local convolutional information extraction and Inverse Wavelet Transformation (IWT) are then performed to restore the original feature map size $x_w^O\in\mathbb{R}^{h\times w\times\xi c}$.
\begin{equation}\label{eq:v1_global}
\begin{aligned}
x^I_{wt}&=\operatorname{WT}\!\left(x_G^I,[f_{LL},f_{LH},f_{HL},f_{HH}]\right),\\
x^O_w&=\operatorname{IWT}\!\left(\operatorname{Conv}(x^I_{wt}),[f_{LL},f_{LH},f_{HL},f_{HH}]\right),
\end{aligned}
\end{equation}
where $f_{LL}=\frac{1}{2}\begin{bmatrix}1&1\\1&1\end{bmatrix}$ is a low-pass filter, and $f_{LH}=\frac{1}{2}\begin{bmatrix}1&-1\\1&-1\end{bmatrix}$, $f_{HL}=\frac{1}{2}\begin{bmatrix}1&1\\-1&-1\end{bmatrix}$, $f_{HH}=\frac{1}{2}\begin{bmatrix}1&-1\\-1&1\end{bmatrix}$ are a set of high-pass filters.
The global output combines the Mamba and wavelet-path features:
\begin{equation}\label{eq:v1_global_merge}
x_G^O=x_m^O+x_w^O,\quad\text{where }x_G^O\in\mathbb{R}^{h\times w\times\xi c}.
\end{equation}

\noindent\textbf{Efficient MK-DeConv.}
This approach extracts local information with varying ERF, enabling multi-receptive field interaction.
For the remaining features, $x_L^I\in\mathbb{R}^{h\times w\times\mu c}$ are selected, where the local channel proportion is denoted as $\mu\leq1-\xi$.
These channels are then divided into $n\in\mathbb{N}$ parts.
Each part $x_{Lj}^I\in\mathbb{R}^{h\times w\times\frac{\mu c}{n}}$ undergoes local convolution operations with different kernel sizes.
Finally, we concatenate the results from the different convolution operations to form the output features $x_L^O\in\mathbb{R}^{h\times w\times\mu c}$.
\begin{equation}\label{eq:v1_local}
\begin{aligned}
x_{Lj}^O&=\operatorname{Conv}\!\left(x_{Lj}^I,k=(2j+1)\right),\quad j\in1,\ldots,n.\\
x_L^O&=\operatorname{Concat}\!\left([x_{L1}^O,\ldots,x_{Ln}^O],\operatorname{dim}=-1\right).
\end{aligned}
\end{equation}

\noindent\textbf{Eliminate redundant identity.}
Finally, we apply identity mapping to the remaining $(1-\xi-\mu)c$ channels to reduce feature redundancy in high-dimensional space~\cite{ghostnet}.
This approach minimizes unnecessary computation and enhances operational efficiency.
The three groups are concatenated and projected to form the output:
\begin{equation}\label{eq:v1_concat}
x^O=P\!\left[x_G^O\,\Vert\,x_L^O\,\Vert\,x^I[(\xi+\mu)c:]\right].
\end{equation}
Here $\Vert$ denotes channel concatenation, and $P$ applies ReLU, a 1$\times$1 convolution, and batch normalization~\cite{batchnorm} in sequence.

\begin{figure}[t!]
\centering
\includegraphics[width=\linewidth]{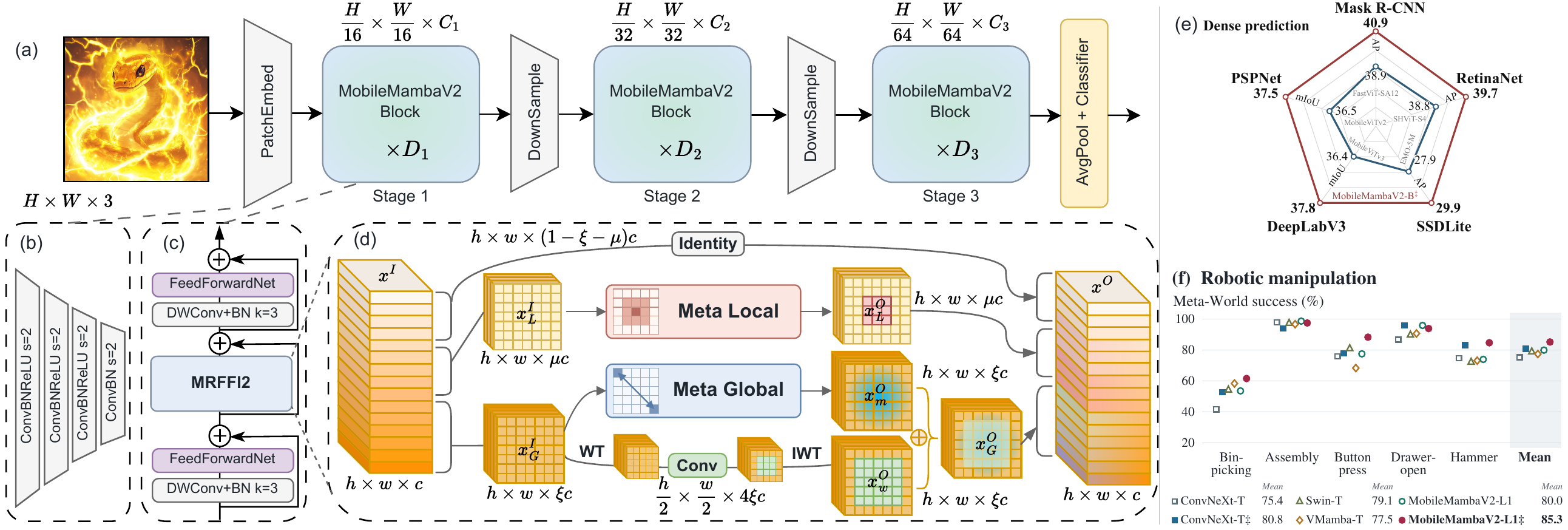}
\caption{\textbf{Left} (a--d): \textbf{Overview of MobileMambaV2}, including the Meta Local and Meta Global operators in MRFFI2. \textbf{Right} (e--f): \textbf{Performance comparisons} with representative backbones on detection, segmentation, and robotic manipulation.}
\label{fig:mobilemamba}\label{fig:v2_overview}
\end{figure}

\subsection{Extension: MobileMambaV2}\label{v2design}

\subsubsection{Multi-Receptive Field Feature Interaction V2}\label{sec:mrffi2}

We revisit the local and global operators of MRFFI and their channel allocation across stages.
Based on this study, we develop MRFFI2.

As shown in Fig.~\ref{fig:v2_overview}, MRFFI2 divides the channels of an input $x^I\in\mathbb{R}^{h\times w\times c}$ into a global group $x_G^I$, a local group $x_L^I$, and an identity group.
The global and local channel proportions are denoted by $\xi$ and $\mu$ as in MobileMamba.
We feed $x_G^I$ into Meta Global $\mathcal G$ and $x_L^I$ into Meta Local $\mathcal L$.
Identity mapping is applied to the remaining $(1-\xi-\mu)c$ channels.
The outputs of the three groups are concatenated and projected to produce the module output:
\begin{equation}\label{eq:mrffi_v2}
x^O=P\!\left[\mathcal G(x_G^I)\,\Vert\,\mathcal L(x_L^I)\,\Vert\,x^I[(\xi+\mu)c:]\right].
\end{equation}

\noindent\textbf{Meta Local architecture.}
For local interaction, we compare depthwise convolution with window attention.
Meta Local partitions $x_L^I$ into non-overlapping windows of $w_s\times w_s$ tokens and applies multi-head self-attention within each window.
Linear projections map the layer-normalized~\cite{layernorm} window features to queries, keys, and values.
For an attention head of dimension $d_h$, the attention operation is defined as
\begin{equation}
\operatorname{Attn}(Q,K,V)=\operatorname{softmax}(QK^\top/\sqrt{d_h})V.
\end{equation}
The outputs of all heads are concatenated and projected before the windows are restored to the original spatial arrangement.
For a fixed window size and channel width, the computational cost grows linearly with the number of tokens~\cite{swin}.
Figure~\ref{fig:v2_design_trajectory} shows that window attention improves classification accuracy over depthwise convolution at the cost of lower throughput.

\noindent\textbf{Meta Global architecture.}
For global interaction, we compare Mamba variants, RWKV variants, and Gated DeltaNet.
We use Mamba2 in Meta Global and further study its state dimension (Fig.~\ref{fig:v2_design_trajectory}).
Increasing the state dimension from 16 to 32 reduces throughput by only 2.1\% for Mamba2, compared with 14.4\% for Mamba1.
This advantage stems in part from Mamba2's SSD algorithm, which uses GPU matrix multiplication units that Mamba1's selective scan does not exploit~\cite{mamba2}.
The final design uses a state dimension of 64.
Meta Global retains WTE-Mamba's wavelet path defined in Eq.~\ref{eq:v1_global} to complement sequence modeling with frequency-specific features.
In the sequence path, a shared input projection and depthwise convolution prepare the features for a raster scan and its reverse. We process the two directions with separate state-space parameters, then realign and sum their outputs in the original spatial order before gated normalization and output projection.
As in WTE-Mamba, the sequence output is scaled channel-wise, while the wavelet subbands are scaled after convolution and before IWT. The two path outputs are then added.

\noindent\textbf{Stage-wise channel allocation.}\label{ablation}
In our three-stage hierarchy, the final stage operates at 1/64 of the input resolution, so a single attention window can cover the entire feature map.
We therefore assign the global channels to Meta Local and retain the identity group.
In stage 2, we further increase the local channel proportion to improve the trade-off between accuracy and throughput (Fig.~\ref{fig:v2_design_trajectory}).

\noindent\textbf{Efficient inference implementation.}
At inference, we follow the original MobileMamba implementation and fuse batch normalization with adjacent convolutional or linear layers.
In MobileMambaV2, we further accelerate the wavelet path with WTConv's Fast Haar Transform CUDA kernels, which perform decomposition and reconstruction through sums and differences instead of generic convolutions.
We also use SSD Kernel Fusion to concatenate the forward and reverse heads for parallel processing with Mamba2's SSD algorithm~\cite{mamba2}.
Together, these two optimizations improve MobileMambaV2-S6 throughput by 7.6\%.

\subsubsection{Scaling the three-stage backbone}\label{v2scaling}

\begin{wrapfigure}[34]{r}{0.488\linewidth}
\vspace{-8pt}
\centering
\captionsetup{type=table,position=top,aboveskip=0pt,belowskip=4pt}
\caption{\textbf{MobileMambaV2 architectures.} $C_s$ and $D_s$ denote stage widths and depths. $\xi$ and $\mu$ denote nominal global and local channel ratios.}
\label{tab:family_configs}
{\footnotesize
\renewcommand{\arraystretch}{1.04}%
\setlength{\tabcolsep}{8.8pt}%
\resizebox{1.0\linewidth}{!}{%
\begin{tabular}{lccccccc}
\toprule[1.5pt]
\multirow{2}{*}{Model} & \multirow{2}{*}{Input} & \multicolumn{3}{c}{Widths $(C_s)$} & \multicolumn{3}{c}{Depths $(D_s)$} \\
\cmidrule(lr){3-5}\cmidrule(l){6-8}
 & & $C_1$ & $C_2$ & $C_3$ & $D_1$ & $D_2$ & $D_3$ \\
\hline
\textbf{T1} & 192 & 104 & 200 & 256 & 1 & 2 & 2 \\
\textbf{T2} & 192 & 144 & 272 & 368 & 1 & 2 & 2 \\
\textbf{T4} & 192 & 176 & 368 & 448 & 1 & 2 & 2 \\
\textbf{S6} & 224 & 192 & 384 & 448 & 1 & 2 & 2 \\
\hline
\textbf{B1/B2/B4} & 256/384/512 & 200 & 376 & 448 & 2 & 3 & 2 \\
\hline
\rowcolor{aprilblue!15}\textbf{L1} & 384 & 272 & 512 & 608 & 2 & 3 & 2 \\
\rowcolor{aprilblue!15}\textbf{L2} & 384 & 300 & 560 & 664 & 3 & 7 & 3 \\
\rowcolor{aprilblue!15}\textbf{L3} & 512 & 400 & 768 & 928 & 4 & 8 & 4 \\
\hline
\multicolumn{8}{l}{\textbf{V1$\to$V2}: $\xi$: (0.8, 0.7, 0.6)$\to$(0.8, 0.55, 0) $\mu$: (0.2, 0.2, 0.3)$\to$(0.2, 0.35, 0.9)} \\
\bottomrule[1.5pt]
\end{tabular}%
}\par}
\vspace{10pt}
\captionsetup{type=figure,position=bottom,aboveskip=6pt,belowskip=0pt}
\includegraphics[width=0.9999\linewidth]{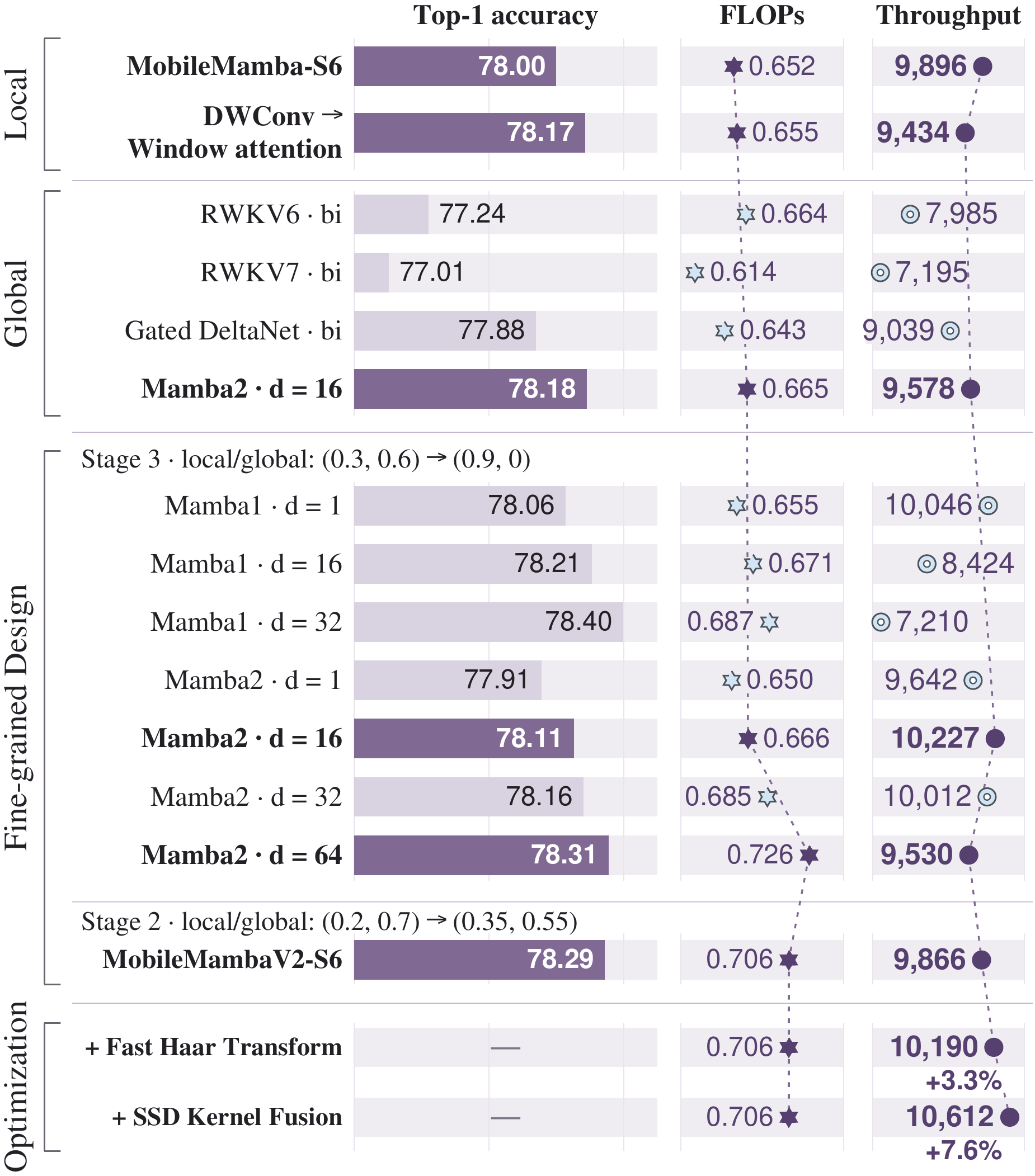}
\caption{\textbf{Incremental Experiments} on ImageNet-1K for MobileMambaV2.}
\label{fig:v2_design_trajectory}
\vspace{-6pt}
\end{wrapfigure}

For lightweight MobileMambaV2 models, we replace MRFFI with MRFFI2 while retaining MobileMamba's stage widths and depths.
To extend the family to larger scales, we use MobileMambaV2-B1 as the base model.
Our study draws on the compound scaling of EfficientNet~\cite{efficientnet} and the nonuniform depth allocation of four-stage backbones such as ConvNeXt~\cite{convnext2022}.
The different stage resolutions motivate revisiting depth allocation in our three-stage hierarchy.
At a fixed input resolution, we compare different depth allocations across the three stages under similar FLOPs.
We also examine joint scaling of width, depth, and input resolution~\cite{fastscaling}.

The comparisons in Section~\ref{sec:ablation} lead us to prioritize width and resolution for MobileMambaV2-L1 while retaining the B1 depths.
MobileMambaV2-L2 adds depth primarily to Stage~2 at the same input resolution.
MobileMambaV2-L3 further increases width, depth, and resolution.
Table~\ref{tab:family_configs} summarizes the configurations of all MobileMambaV2 models.

\subsubsection{DINOv3-Guided Representation Distillation}\label{sec:distill_method}\label{strategies}

We learn our features through knowledge distillation from a pretrained DINOv3 model~\cite{dinov3}.
The released checkpoint does not include the pretrained DINO and iBOT head weights, so we derive supervision directly from the backbone.
As in DINOv2~\cite{dinov2}, we apply supervision at both the image and patch levels.

\noindent\textbf{Image-level distillation.}
Let $g^t$ and $g^s$ denote the teacher and student image vectors extracted from the same input.
We use the output CLS token of DINOv3 ViT-L/16 as $g^t$.
As MobileMambaV2 has no CLS token, we obtain $g^s$ from its final feature map through global average pooling followed by a linear projection to the teacher dimension.
We define the image-level similarity distributions over a shared queue $\{q_j\}_{j=1}^{K}$ of teacher features:
\begin{equation}
p^a_j=\frac{\exp(\langle\hat g^a,\hat q_j\rangle/\tau_g)}
{\sum_{k=1}^{K}\exp(\langle\hat g^a,\hat q_k\rangle/\tau_g)},
\quad a\in\{t,s\},
\end{equation}
where $\hat g^a=\frac{g^a}{\|g^a\|_2}$ and $\hat q_j=\frac{q_j}{\|q_j\|_2}$ are normalized vectors, $\tau_g$ is the temperature, and $K$ is the queue size.

\noindent\textbf{Patch-level distillation.}
At the patch level, we partition the input into $N$ non-overlapping 16$\times$16 patches and extract a teacher feature vector for each patch.
We use a linear projection and bilinear interpolation to match the student feature map to the teacher's shape.
Let $z^t_u$ and $z^s_u$ denote the teacher feature and the aligned student feature at patch location $u$.
The similarity distribution of patch $u$ over all $N$ patches is
\begin{equation}
p^a_{uv}=\frac{\exp(\langle\hat z^a_u,\hat z^a_v\rangle/\tau_\ell)}
{\sum_{k=1}^{N}\exp(\langle\hat z^a_u,\hat z^a_k\rangle/\tau_\ell)},
\quad a\in\{t,s\},
\end{equation}
where $\hat z^a_u=\frac{z^a_u}{\|z^a_u\|_2}$ is the normalized feature at patch location $u$, and $\tau_\ell$ is the patch-level temperature.

During training, we keep the teacher frozen and optimize the student with the combined objective
\begin{equation}
\mathcal{L}_{\mathrm d}
=
\operatorname{KL}(p^t\Vert p^s)
+
\lambda\,\frac{1}{N}\sum_{u=1}^{N}
\operatorname{KL}(p^t_{u\cdot}\Vert p^s_{u\cdot}).
\end{equation}
Here, $\lambda$ weights the patch-level term.

%% file: sec/4_experiment.tex
\section{Experiments}\label{sec:exp}

\begin{table}[t!]
\centering
\caption{\textbf{Lightweight MobileMambaV2 on ImageNet-1K.} $^{\dagger}$ marks enhanced training for MobileMamba and MobileMambaV2.}
\label{tab:cls}
\begin{minipage}[b]{0.488\linewidth}
\centering
\aprilsaveref{%
\renewcommand{\arraystretch}{1.02}%
\setlength{\tabcolsep}{3.5pt}%
\resizebox{1.0\linewidth}{!}{%
\begin{tabular}{lccccc}
\toprule[1.5pt]
Model & FLOPs (M) & Params (M) & Input & Top-1 & Venue \\
\hline
GhostNet 0.5$\times$ & 45 & 2.6 & 224 & 66.3 & CVPR'20 \\
MobileNetV3-Small 0.75$\times$ & 73 & 2.8 & 224 & 65.4 & ICCV'19 \\
MobileNetV2 0.5$\times$ & 97 & 1.9 & 224 & 65.4 & CVPR'18 \\
EfficientViT-M0 & 79 & 2.3 & 224 & 63.2 & CVPR'23 \\
EfficientViT-M1 & 167 & 3.0 & 224 & 68.4 & CVPR'23 \\
MobileViT-XXS & 400 & 1.3 & 256 & 69.0 & ICLR'22 \\
MobileMamba-T1 & 134 & 4.7 & 192 & 69.0 & -- \\
MobileMamba-T1$^{\dagger}$ & 134 & 4.7 & 192 & 73.0 & -- \\
\rowcolor{aprilblue!15}\textbf{MobileMambaV2-T1} & 162 & 5.0 & 192 & 69.3 & -- \\
\rowcolor{aprilblue!15}\textbf{MobileMambaV2-T1}$^{\dagger}$ & 162 & 5.0 & 192 & 73.1 & -- \\
\hline
MobileOne-S0~\cite{mobileone} & 275 & 2.1 & 224 & 71.4 & CVPR'23 \\
ShuffleNetV2$\times$1.5~\cite{shufflenetv2} & 300 & 3.5 & 224 & 72.6 & ECCV'18 \\
FasterNet-T0~\cite{fasternet} & 340 & 3.9 & 224 & 71.9 & CVPR'23 \\
EfficientViT-M2~\cite{efficientvit} & 201 & 4.2 & 224 & 70.8 & CVPR'23 \\
SHViT-S1~\cite{shvit} & 241 & 6.3 & 224 & 72.8 & CVPR'24 \\
EdgeNeXt-XXS~\cite{edgenext} & 260 & 1.3 & 224 & 71.2 & ECCVW'22 \\
EMO-1M~\cite{emo} & 261 & 1.3 & 224 & 71.5 & ICCV'23 \\
MobileViTv3-0.5~\cite{mobilevitv3} & 481 & 1.4 & 256 & 72.3 & arXiv'2209 \\
MobileMamba-T2 & 255 & 8.8 & 192 & 73.6 & CVPR'25 \\
MobileMamba-T2$^{\dagger}$ & 255 & 8.8 & 192 & 76.9 & CVPR'25 \\
\rowcolor{aprilblue!15}\textbf{MobileMambaV2-T2} & 285 & 9.2 & 192 & 74.1 & -- \\
\rowcolor{aprilblue!15}\textbf{MobileMambaV2-T2}$^{\dagger}$ & 285 & 9.2 & 192 & 77.2 & -- \\
\hline
InceptionNeXt-A~\cite{inceptionnext} & 510 & 4.2 & 224 & 75.3 & CVPR'24 \\
MobileOne-S1~\cite{mobileone} & 825 & 4.8 & 224 & 75.9 & CVPR'23 \\
EfficientViT-M4~\cite{efficientvit} & 299 & 8.8 & 224 & 74.3 & CVPR'23 \\
SHViT-S2~\cite{shvit} & 366 & 11.4 & 224 & 75.2 & CVPR'24 \\
EfficientFormerV2-S0~\cite{efficientformerv2} & 400 & 3.5 & 224 & 75.7 & ICCV'23 \\
EMO-2M~\cite{emo} & 439 & 2.3 & 224 & 75.1 & ICCV'23 \\
EdgeNeXt-XS~\cite{edgenext} & 540 & 2.3 & 224 & 75.0 & ECCVW'22 \\
VRWKV-T~\cite{vrwkv} & 1200 & 6.2 & 224 & 75.1 & ICLR'25 \\
MobileMamba-T4 & 413 & 14.2 & 192 & 76.1 & CVPR'25 \\
MobileMamba-T4$^{\dagger}$ & 413 & 14.2 & 192 & 78.9 & CVPR'25 \\
\rowcolor{aprilblue!15}\textbf{MobileMambaV2-T4} & 452 & 14.6 & 192 & 76.4 & -- \\
\rowcolor{aprilblue!15}\textbf{MobileMambaV2-T4}$^{\dagger}$ & 452 & 14.6 & 192 & 79.1 & -- \\
\hline
ConvNeXtV2-F~\cite{convnextv2} & 780 & 5.2 & 224 & 78.0 & CVPR'23 \\
FasterNet-T1~\cite{fasternet} & 850 & 7.6 & 224 & 76.2 & CVPR'23 \\
MobileOne-S2~\cite{mobileone} & 1299 & 7.8 & 224 & 77.4 & CVPR'23 \\
EfficientViT-M5~\cite{efficientvit} & 522 & 12.4 & 224 & 77.1 & CVPR'23 \\
SHViT-S3~\cite{shvit} & 601 & 14.2 & 224 & 77.4 & CVPR'24 \\
MobileViTv3-XS~\cite{mobilevitv3} & 927 & 2.5 & 256 & 76.7 & arXiv'2209 \\
EfficientVMamba-T~\cite{efficientvmamba} & 800 & 6.0 & 224 & 76.5 & AAAI'25 \\
Vim-Ti~\cite{vim} & 1500 & 7.0 & 224 & 76.1 & ICML'24 \\
LocalVim-T~\cite{localmamba} & 1500 & 8.0 & 224 & 76.2 & arXiv'2403 \\
MobileMamba-S6 & 652 & 15.0 & 224 & 78.0 & CVPR'25 \\
MobileMamba-S6$^{\dagger}$ & 652 & 15.0 & 224 & 80.7 & CVPR'25 \\
\rowcolor{aprilblue!15}\textbf{MobileMambaV2-S6} & 706 & 15.4 & 224 & 78.3 & -- \\
\rowcolor{aprilblue!15}\textbf{MobileMambaV2-S6}$^{\dagger}$ & 706 & 15.4 & 224 & 80.8 & -- \\
\bottomrule[1.5pt]
\end{tabular}%
}%
}%
\usebox{\aprilboxref}%
\end{minipage}\hfill
\begin{minipage}[b]{0.488\linewidth}
\centering
\renewcommand{\arraystretch}{1.23}%
\setlength{\tabcolsep}{3.5pt}%
\resizebox{1.0\linewidth}{\ht\aprilboxref}{\raisebox{\depth}{%
\begin{tabular}{lccccc}
\toprule[1.5pt]
Model & FLOPs (M) & Params (M) & Input & Top-1 & Venue \\
\hline
RepViT-M0.9~\cite{repvit} & 832 & 5.1 & 224 & 78.7 & CVPR'24 \\
MambaOut-Femto~\cite{mambaout} & 1200 & 7.0 & 224 & 78.9 & CVPR'25 \\
ConvNeXtV2-P~\cite{convnextv2} & 1370 & 9.1 & 224 & 79.7 & CVPR'23 \\
MobileOne-S4~\cite{mobileone} & 2978 & 14.8 & 224 & 79.4 & CVPR'23 \\
EMO-6M~\cite{emo} & 961 & 6.1 & 224 & 79.0 & ICCV'23 \\
SHViT-S4~\cite{shvit} & 986 & 16.5 & 256 & 79.4 & CVPR'24 \\
MPViT-T~\cite{mpvit} & 1600 & 5.8 & 224 & 78.2 & CVPR'22 \\
EfficientVMamba-S~\cite{efficientvmamba} & 1300 & 11.0 & 224 & 78.7 & AAAI'25 \\
ViL-T~\cite{vil} & 1500 & 6.0 & 224 & 78.3 & arXiv'2406 \\
PlainMamba-L1~\cite{plainmamba} & 3000 & 7.0 & 224 & 77.9 & BMVC'24 \\
MobileMamba-B1 & 1080 & 17.1 & 256 & 79.9 & CVPR'25 \\
MobileMamba-B1$^{\dagger}$ & 1080 & 17.1 & 256 & 82.2 & CVPR'25 \\
\rowcolor{aprilblue!15}\textbf{MobileMambaV2-B1} & 1219 & 17.8 & 256 & 80.2 & -- \\
\rowcolor{aprilblue!15}\textbf{MobileMambaV2-B1}$^{\dagger}$ & 1219 & 17.8 & 256 & 82.4 & -- \\
\hline
ConvNeXtV2-N~\cite{convnextv2} & 2450 & 15.6 & 224 & 81.2 & CVPR'23 \\
FasterNet-S~\cite{fasternet} & 4560 & 31.1 & 224 & 81.3 & CVPR'23 \\
EfficientViT-M5r384~\cite{efficientvit} & 1486 & 12.4 & 384 & 79.8 & CVPR'23 \\
SHViT-S4r384~\cite{shvit} & 2225 & 16.5 & 384 & 81.0 & CVPR'24 \\
MPViT-XS~\cite{mpvit} & 2900 & 10.5 & 224 & 80.9 & CVPR'22 \\
VRWKV-S~\cite{vrwkv} & 4600 & 23.8 & 224 & 80.1 & ICLR'25 \\
LocalVim-S~\cite{localmamba} & 4800 & 28.0 & 224 & 81.2 & arXiv'2403 \\
ViL-S~\cite{vil} & 5100 & 23.0 & 224 & 81.5 & arXiv'2406 \\
MobileMamba-B2 & 2427 & 17.1 & 384 & 81.6 & CVPR'25 \\
MobileMamba-B2$^{\dagger}$ & 2427 & 17.1 & 384 & 83.3 & CVPR'25 \\
\rowcolor{aprilblue!15}\textbf{MobileMambaV2-B2} & 2738 & 17.8 & 384 & 81.8 & -- \\
\rowcolor{aprilblue!15}\textbf{MobileMambaV2-B2}$^{\dagger}$ & 2738 & 17.8 & 384 & 83.3 & -- \\
\hline
InceptionNeXt-T~\cite{inceptionnext} & 4200 & 28.0 & 224 & 82.3 & CVPR'24 \\
EfficientViT-M5r512~\cite{efficientvit} & 2670 & 12.4 & 512 & 80.8 & CVPR'23 \\
SHViT-S4r512~\cite{shvit} & 3973 & 16.5 & 512 & 82.0 & CVPR'24 \\
MobileViTv3-1.0~\cite{mobilevitv3} & 4220 & 5.1 & 384 & 79.7 & arXiv'2209 \\
EfficientVMamba-B~\cite{efficientvmamba} & 4000 & 33.0 & 224 & 81.8 & AAAI'25 \\
Vim-S~\cite{vim} & 5100 & 26.0 & 224 & 80.5 & ICML'24 \\
PlainMamba-L2~\cite{plainmamba} & 8100 & 25.0 & 224 & 81.6 & BMVC'24 \\
VRWKV-B~\cite{vrwkv} & 18200 & 93.7 & 224 & 82.0 & ICLR'25 \\
ViL-B~\cite{vil} & 18600 & 89.0 & 224 & 82.4 & arXiv'2406 \\
MobileMamba-B4 & 4313 & 17.1 & 512 & 82.5 & CVPR'25 \\
MobileMamba-B4$^{\dagger}$ & 4313 & 17.1 & 512 & 83.6 & CVPR'25 \\
\rowcolor{aprilblue!15}\textbf{MobileMambaV2-B4} & 4875 & 17.8 & 512 & 82.7 & -- \\
\rowcolor{aprilblue!15}\textbf{MobileMambaV2-B4}$^{\dagger}$ & 4875 & 17.8 & 512 & 83.7 & -- \\
\bottomrule[1.5pt]
\end{tabular}%
}}%
\end{minipage}
\end{table}

\begin{table}[t!]
\centering
\aprilsaveref{%
\renewcommand{\arraystretch}{1.12}%
\setlength{\tabcolsep}{1.8pt}%
\resizebox{0.488\linewidth}{!}{%
\begin{tabular}{lcccccccc}
\toprule[1.5pt]
\multirow{2}{*}{Model} & FLOPs & Params & \multirow{2}{*}{Input} & \multicolumn{2}{c}{TP (img/s)} & \multicolumn{2}{c}{Latency (ms)} & \multirow{2}{*}{Top-1} \\
\cmidrule(lr){5-6}\cmidrule(lr){7-8}
  & (M) & (M) & & GPU & CPU & CPU & GPU & \\
\hline
EfficientViT-M2 & 201 & 4.2 & 224 & 18693 & 830.5 & 1.2 & 2.8 & 70.8 \\
EMO-1M~\cite{emo} & 261 & 1.3 & 224 & 8361 & 199.2 & 5.0 & 4.5 & 71.5 \\
MobileMamba-T2 & 255 & 8.8 & 192 & 16665 & 310.9 & 3.2 & 5.8 & 73.6 \\
\rowcolor{aprilblue!15}\textbf{MobileMambaV2-T2} & 285 & 9.2 & 192 & 17852 & 315.5 & 3.2 & 3.9 & 74.1 \\
\hline
EMO-2M & 439 & 2.3 & 224 & 6301 & 137.5 & 7.1 & 5.3 & 75.1 \\
MobileMamba-T4 & 413 & 14.2 & 192 & 13188 & 234.7 & 4.3 & 6.1 & 76.1 \\
\rowcolor{aprilblue!15}\textbf{MobileMambaV2-T4} & 452 & 14.6 & 192 & 14306 & 234.4 & 4.3 & 4.4 & 76.4 \\
\hline
EfficientVMamba-T~\cite{efficientvmamba} & 800 & 6.0 & 224 & 6285 & 10.2 & 92.6 & 39.4 & 76.5 \\
MobileMamba-S6 & 652 & 15.0 & 224 & 9882 & 111.8 & 8.9 & 6.7 & 78.0 \\
\rowcolor{aprilblue!15}\textbf{MobileMambaV2-S6} & 706 & 15.4 & 224 & 10646 & 141.6 & 7.1 & 5.5 & 78.3 \\
\hline
EfficientVMamba-S & 1300 & 11.0 & 224 & 3327 & 7.9 & 125.7 & 52.2 & 78.7 \\
MobileMamba-B1 & 1080 & 17.1 & 256 & 5904 & 70.6 & 14.2 & 6.9 & 79.9 \\
\rowcolor{aprilblue!15}\textbf{MobileMambaV2-B1} & 1219 & 17.8 & 256 & 6011 & 88.7 & 11.3 & 6.7 & 80.2 \\
\hline
EfficientVMamba-B & 4000 & 33.0 & 224 & 648 & 5.1 & 194.5 & 82.3 & 81.8 \\
MobileMamba-B2 & 2427 & 17.1 & 384 & 2795 & 38.7 & 25.8 & 12.6 & 81.6 \\
\rowcolor{aprilblue!15}\textbf{MobileMambaV2-B2} & 2738 & 17.8 & 384 & 2790 & 49.3 & 20.2 & 7.8 & 81.8 \\
\hline
ConvNeXt-T~\cite{convnext2022} & 4500 & 29.0 & 224 & 1430 & 66.7 & 14.9 & 6.3 & 82.1 \\
VMamba-T~\cite{vmamba} & 4900 & 30.0 & 224 & 1683 & 18.5 & 53.0 & 29.7 & 82.6 \\
Vim-S~\cite{vim} & 5300 & 26.0 & 224 & 807 & 1.3 & 746.8 & 259.6 & 80.5 \\
\rowcolor{aprilblue!15}\textbf{MobileMambaV2-L1} & 4900 & 32.2 & 384 & 2020 & 36.6 & 27.2 & 10.0 & 82.7 \\
\bottomrule[1.5pt]
\end{tabular}%
}%
}%
\begin{minipage}[b]{0.488\linewidth}
\centering
\aprilpairedcaption{%
\caption{\textbf{Scaling MobileMambaV2} on ImageNet-1K. Throughput is measured on a single NVIDIA A800 GPU.}%
\label{tab:throughput_cls}%
}%
\renewcommand{\arraystretch}{1.05}%
\setlength{\tabcolsep}{4.8pt}%
\resizebox{1.0\linewidth}{\ht\aprilboxref}{\raisebox{\depth}{%
\footnotesize
\begin{tabular}{lccccc}
\toprule[1.5pt]
Model & FLOPs (G) & Params (M) & Input & TP (img/s) & Top-1 \\
\hline
ConvNeXt-T & 4.5 & 29.0 & 224 & 1430 & 82.1 \\
ConvNeXt-S & 8.7 & 50.0 & 224 & 801 & 83.1 \\
ConvNeXt-B & 15.4 & 89.0 & 224 & 503 & 83.8 \\
ConvNeXt-L~\cite{convnext2022} & 34.4 & 198.0 & 224 & 243 & 84.3 \\
\hline
DeiT-S~\cite{training} & 4.6 & 22.0 & 224 & 1775 & 79.8 \\
DeiT-B & 17.5 & 86.0 & 224 & 502 & 81.8 \\
HiViT-T~\cite{hivit} & 4.6 & 19.0 & 224 & 1400 & 82.1 \\
HiViT-S & 9.1 & 38.0 & 224 & 719 & 83.5 \\
HiViT-B & 15.9 & 66.0 & 224 & 462 & 83.8 \\
Swin-T~\cite{swin} & 4.5 & 28.0 & 224 & 1241 & 81.3 \\
Swin-S & 8.7 & 50.0 & 224 & 711 & 83.0 \\
Swin-B & 15.4 & 88.0 & 224 & 453 & 83.5 \\
XCiT-S24~\cite{xcit} & 9.2 & 48.0 & 224 & 690 & 82.6 \\
XCiT-M24 & 16.2 & 84.0 & 224 & 433 & 82.7 \\
\hline
S4ND-Conv-T~\cite{s4nd} & 5.2 & 30.0 & 224 & 748 & 82.2 \\
S4ND-ViT-B~\cite{s4nd} & 17.1 & 89.0 & 224 & 414 & 80.4 \\
Vim-S~\cite{vim} & 5.3 & 26.0 & 224 & 807 & 80.5 \\
VMamba-T~\cite{vmamba} & 4.9 & 30.0 & 224 & 1683 & 82.6 \\
VMamba-S~\cite{vmamba} & 8.7 & 50.0 & 224 & 847 & 83.6 \\
VMamba-B~\cite{vmamba} & 15.4 & 89.0 & 224 & 634 & 83.9 \\
\hline
\rowcolor{aprilblue!15}\textbf{MobileMambaV2-L1} & 4.9 & 32.2 & 384 & 2020 & 82.7 \\
\rowcolor{aprilblue!15}\textbf{MobileMambaV2-L2} & 9.1 & 60.4 & 384 & 1117 & 83.6 \\
\rowcolor{aprilblue!15}\textbf{MobileMambaV2-L3} & 34.2 & 132.9 & 512 & 409 & 84.3 \\
\bottomrule[1.5pt]
\end{tabular}%
}}%
\end{minipage}\hfill
\begin{minipage}[b]{0.488\linewidth}
\centering
\aprilpairedcaption{%
\caption{\textbf{Efficiency comparison.} We measure inference latency on an M4 MacBook Air.}%
\label{tab:efficiency}%
}%
\usebox{\aprilboxref}%
\end{minipage}
\end{table}

\subsection{Implementation Details}
We evaluate MobileMambaV2 on ImageNet-1K classification~\cite{imagenet}, COCO detection and instance segmentation~\cite{coco}, ADE20K semantic segmentation~\cite{ade20k}, and Meta-World robotic manipulation~\cite{metaworld}.

\noindent\textbf{Image classification.}
For standard supervised classification, we train MobileMambaV2 from scratch for 300 epochs at the input resolutions specified in Table~\ref{tab:family_configs}.
We use AdamW~\cite{adamw} with betas (0.9, 0.999), weight decay 0.05, a learning rate of 0.003, and a global batch size of 1024.
The learning rate follows a cosine schedule with 20 warmup epochs.
Training uses RandAugment~\cite{randaugment}, Mixup~\cite{mixup}, CutMix~\cite{cutmix}, and random erasing~\cite{erasing}, together with label smoothing~\cite{labelsmoothing} of $0.1$ and stochastic depth~\cite{depth}.
For the enhanced models$^{\dagger}$, we train for 1000 epochs with knowledge distillation~\cite{training} from a TResNet-L~\cite{tresnet} teacher.
Following the throughput evaluation protocol of VMamba~\cite{vmamba}, we measure throughput on a single NVIDIA A800 GPU with a batch size of 256.

\noindent\textbf{Feature distillation.}
For feature distillation, we select DINOv3 ViT-L/16 as the teacher for MobileMambaV2-B and L1--L3.
All four variants are trained on ImageNet-1K for 300 epochs.
We use AdamW~\cite{adamw} with a weight decay of 0.04 and a global batch size of 1024.
During training we mix 256$\times$256 and 512$\times$512 inputs in a 2:1 ratio.
We use data augmentation similar to classification training.
For distillation loss $\mathcal{L}_{\mathrm d}$, we set the image-level queue size $K$ to 8192, both temperatures $\tau_g$ and $\tau_\ell$ to 0.07, and the patch loss weight $\lambda$ to 1.
Models pretrained with DINOv3 distillation are marked with $^{\ddagger}$.

\noindent\textbf{Downstream tasks.}
We compare supervised and distilled backbones on detection, segmentation, and robotic manipulation.
We re-evaluate the MobileMamba baselines using the same codebase as MobileMambaV2.
Object detection and instance segmentation experiments on MS COCO 2017 use MMDetection~\cite{mmdetection} with AdamW.
We train Mask R-CNN~\cite{maskrcnn} and RetinaNet~\cite{retinanet} for 12 epochs and SSDLite~\cite{mobilenetv2} for 120 epochs.
We report box AP for all three models and mask AP for Mask R-CNN.
On ADE20K, we train DeepLabV3~\cite{deeplabv3} and PSPNet~\cite{pspnet} with MMSegmentation~\cite{mmsegmentation} for 80,000 iterations and report mIoU.
For Meta-World~\cite{metaworld}, we use frozen backbone features for behavior cloning on five tasks.
We train each policy for 100 epochs using 25 demonstrations per task.
We evaluate each policy every 10 epochs and report the mean success rate.

\subsection{Classification and Model Scaling}
\noindent\textbf{Lightweight classification.}
Table~\ref{tab:cls} compares MobileMambaV2 with recent lightweight backbones on ImageNet-1K.
The new T1 variant extends the family to 162M FLOPs and achieves 69.3 Top-1.
For the six variants from T2 to B4, MobileMambaV2 improves Top-1 by +0.2 to +0.5$\uparrow$ over the conference version.
MobileMambaV2-T4 gains +1.3$\uparrow$ over VRWKV-T with about 1/3 of its FLOPs, while S6 reaches 78.3 Top-1 with fewer FLOPs than EfficientVMamba-T.
Additionally, the use of training strategies$^{\dagger}$ further improves model performance.
MobileMambaV2-B4$^{\dagger}$ reaches 83.7 Top-1 and outperforms Vim-S by +3.2$\uparrow$ at comparable FLOPs. Notably, the architectural improvements remain effective under enhanced training.
For example, MobileMambaV2-T2/S6/B1$^{\dagger}$ outperform their MobileMamba counterparts by +0.3/+0.1/+0.2$\uparrow$.

\noindent\textbf{Scaling to larger backbones.}
MobileMambaV2 also remains competitive at larger scales, as shown in Table~\ref{tab:throughput_cls}.
At 4.9G FLOPs, MobileMambaV2-L1 achieves 82.7 Top-1, surpassing the state-of-the-art VMamba-T with 1.20$\times$ its throughput.
The comparison with ConvNeXt further confirms this advantage across the L-series.
L1 and L2 improve Top-1 by +0.6/+0.5$\uparrow$ over ConvNeXt-T/S, delivering 1.41/1.39$\times$ the throughput.
At the largest scale, L3 matches ConvNeXt-L on 84.3 Top-1 while achieving 1.68$\times$ its throughput.

\noindent\textbf{Efficiency analysis.}
The results in Table~\ref{tab:efficiency} demonstrate that MobileMambaV2 generally offers a favorable trade-off between accuracy and inference speed.
For example, S6 improves Top-1 by 0.3 over MobileMamba-S6, with higher A800 throughput and lower M4 latency.
However, on the edge device (M4 MacBook Air), MobileMambaV2-T2 and L1 still lag behind EfficientViT-M2 and ConvNeXt-T in CPU and GPU latency, respectively.
This gap reflects that the current Mamba operator implementation on edge hardware needs further engineering.
Nevertheless, compared to other Mamba-based methods, MobileMambaV2 achieves only 3.9\%--33.7\% of their M4 GPU latency while delivering an average +1.1$\uparrow$ Top-1 over EfficientVMamba, VMamba, and Vim.

\providecommand{\aprilisomatch}[3]{%
  \begingroup
  \setlength{\apriltargetht}{#1}%
  \setlength{\extrarowheight}{0pt}%
  \sbox{\aprilboxtmp}{\raisebox{\depth}{#3}}%
  \sbox{\aprilboxcap}{\resizebox{1.0\linewidth}{!}{\usebox{\aprilboxtmp}}}%
  \ifdim\apriltargetht>\ht\aprilboxcap
    \setlength{\aprilextrarow}{\dimexpr
      (\apriltargetht-\ht\aprilboxcap)
      *\numexpr\wd\aprilboxtmp/262144\relax
      /\numexpr\linewidth/262144\relax
      /#2\relax}%
  \else
    \setlength{\aprilextrarow}{0pt}%
  \fi
  \setlength{\extrarowheight}{\aprilextrarow}%
  \resizebox{1.0\linewidth}{\apriltargetht}{\raisebox{\depth}{#3}}%
  \endgroup
}

\begin{table}[t!]
\centering
\aprilsaveref{%
\footnotesize
\renewcommand{\arraystretch}{1.10}%
\setlength{\tabcolsep}{7.4pt}%
\resizebox{0.488\linewidth}{!}{%
\begin{tabular}{lcccc}
\toprule[1.5pt]
Backbone & Input & FLOPs (G) & Params (M) & $AP$ \\
\hline
MobileNetV1~\cite{mobilenet} & 320 & 1.3 & 5.1 & 22.2 \\
MobileNetV2~\cite{mobilenetv2} & 320 & 0.8 & 4.3 & 22.1 \\
MobileNetV3~\cite{mobilenetv3} & 320 & 0.6 & 5.0 & 22.0 \\
MobileViTv1-XXS~\cite{mobilevit} & 320 & 0.9 & 1.7 & 19.9 \\
MobileViTv2-0.5~\cite{mobilevitv2} & 320 & 0.9 & 2.0 & 21.2 \\
EMO-1M~\cite{emo} & 320 & 0.6 & 2.3 & 22.0 \\
MobileMamba-B1 & 320 & 1.7 & 18.0 & 24.0 \\
\rowcolor{aprilblue!15}\mbox{\textbf{MobileMambaV2-B1}} & 320 & 1.7 & 18.7 & 24.2 \\
\rowcolor{aprilblue!15}\mbox{\textbf{MobileMambaV2-B}$^{\ddagger}$} & 320 & 1.7 & 18.7 & \textbf{24.4} \\
\hline
ResNet-50~\cite{resnet} & 512 & 8.8 & 26.6 & 25.2 \\
EdgeNeXt-S~\cite{edgenext} & 512 & 2.1 & 6.2 & 27.9 \\
MobileViTv2-0.75~\cite{mobilevitv2} & 512 & 1.8 & 3.6 & 24.6 \\
EMO-2M~\cite{emo} & 512 & 0.9 & 3.3 & 25.2 \\
MobileViTv1-S~\cite{mobilevit} & 512 & 3.4 & 5.7 & 27.7 \\
MobileViTv2-1.25~\cite{mobilevitv2} & 512 & 4.7 & 8.2 & 27.8 \\
EMO-5M~\cite{emo} & 512 & 1.8 & 6.0 & 27.9 \\
MobileMamba-B1 & 512 & 4.4 & 18.0 & 29.5 \\
\rowcolor{aprilblue!15}\mbox{\textbf{MobileMambaV2-B1}} & 512 & 4.5 & 18.7 & 29.8 \\
\rowcolor{aprilblue!15}\mbox{\textbf{MobileMambaV2-B}$^{\ddagger}$} & 512 & 4.5 & 18.7 & \textbf{29.9} \\
\bottomrule[1.5pt]
\end{tabular}%
}%
}%
\begin{minipage}[b]{0.488\linewidth}
\centering
\aprilpairedcaption{%
\caption{\textbf{Semantic segmentation} on ADE20K with DeepLabV3 and PSPNet at 512$\times$512.}%
\label{table:seg_three}%
}%
\footnotesize
\renewcommand{\arraystretch}{1.04}%
\setlength{\tabcolsep}{6.2pt}%
\aprilisomatch{\ht\aprilboxref}{21}{%
\begin{tabular}{clcccc}
\toprule[1.5pt]
      & \multirow{2}{*}{Backbone} & TP & FLOPs & Params & \multirow{2}{*}{mIoU} \\
      & & (img/s) & (G) & (M) & \\
\hline
\multirow{10}{*}{\rotatebox{90}{\makecell[c]{DeepLabV3\\~\cite{deeplabv3}}}}
 & MobileOne~\cite{mobileone} & 342 & 14.7 & 28.4  & 36.2  \\
 & MobileViTv2-0.5~\cite{mobilevitv2} & 453 & 26.1 & 6.3   & 31.9  \\
 & MobileViTv3-0.5~\cite{mobilevitv3} & 449 & -     & 6.3   & 33.5  \\
 & EMO-1M~\cite{emo} & 696 & 2.4  & 5.6   & 33.5  \\
 & MobileViTv2-0.75~\cite{mobilevitv2} & 349 & 40.0 & 9.6   & 34.7  \\
 & MobileViTv3-0.75~\cite{mobilevitv3} & 342 & -     & 9.7   & 36.4  \\
 & EMO-2M~\cite{emo} & 589 & 3.5  & 6.6   & 35.3  \\
 & MobileMamba-B4 & 718 & 4.7  & 23.0  & 36.6  \\
 & \cellcolor{aprilblue!15}\textbf{MobileMambaV2-B4} & \cellcolor{aprilblue!15}741 & \cellcolor{aprilblue!15}5.3 & \cellcolor{aprilblue!15}23.7 & \cellcolor{aprilblue!15}37.0 \\
 & \cellcolor{aprilblue!15}\mbox{\textbf{MobileMambaV2-B}$^{\ddagger}$} & \cellcolor{aprilblue!15}741 & \cellcolor{aprilblue!15}5.3 & \cellcolor{aprilblue!15}23.7 & \cellcolor{aprilblue!15}\textbf{37.8} \\
\hline
\multirow{9}{*}{\rotatebox{90}{\makecell[c]{PSPNet\\~\cite{pspnet}}}} & MobileNetV2~\cite{mobilenetv2} & 332 & 53.1 & 13.7  & 29.7  \\
 & MobileViTv2-0.5~\cite{mobilevitv2} & 504 & 15.4 & 3.6   & 31.8  \\
 & EMO-1M~\cite{emo} & 637 & 2.1  & 4.3   & 33.2  \\
 & MobileViTv2-0.75~\cite{mobilevitv2} & 371 & 26.6 & 6.2   & 35.2  \\
 & MobileViTv2-1.0~\cite{mobilevitv2} & 297 & 40.3 & 9.4   & 36.5  \\
 & EMO-2M~\cite{emo} & 539 & 3.1  & 5.5   & 34.5  \\
 & MobileMamba-B4 & 659 & 4.5  & 20.5  & 36.9  \\
 & \cellcolor{aprilblue!15}\textbf{MobileMambaV2-B4} & \cellcolor{aprilblue!15}677 & \cellcolor{aprilblue!15}5.1 & \cellcolor{aprilblue!15}21.3 & \cellcolor{aprilblue!15}36.9 \\
 & \cellcolor{aprilblue!15}\mbox{\textbf{MobileMambaV2-B}$^{\ddagger}$} & \cellcolor{aprilblue!15}677 & \cellcolor{aprilblue!15}5.1 & \cellcolor{aprilblue!15}21.3 & \cellcolor{aprilblue!15}\textbf{37.5} \\
\bottomrule[1.5pt]
\end{tabular}%
}%
\end{minipage}\hfill
\begin{minipage}[b]{0.488\linewidth}
\centering
\aprilpairedcaption{%
\caption{\textbf{Object detection} performance on COCO with SSDLite at 320$\times$320 and 512$\times$512.}%
\label{table:det_coco_ssdlite}%
}%
\usebox{\aprilboxref}%
\end{minipage}
\end{table}

\subsection{MobileMambaV2 on Downstream Tasks}\label{sec:dense_results}

\noindent\textbf{Semantic segmentation.}
Consistent with the classification results, MobileMambaV2 also achieves competitive semantic segmentation performance on ADE20K.
As shown in Table~\ref{table:seg_three}, MobileMambaV2-B4 gains +0.4$\uparrow$ mIoU over MobileMamba-B4 with DeepLabV3, while both backbones reach 36.9 with PSPNet. DINOv3 distillation further improves both backbones, with gains of +0.8$\uparrow$ mIoU for DeepLabV3 and +0.6$\uparrow$ for PSPNet. The distilled PSPNet model reaches 37.5 mIoU, exceeding MobileViTv2-1.0 by +1.0$\uparrow$ with about 2.5$\times$ its throughput.

\noindent\textbf{Object detection and instance segmentation.}
The results on MS COCO 2017 are presented in Tables~\ref{table:det_coco_ssdlite} and~\ref{tab:objdet}.
Classification-pretrained MobileMambaV2-B1 slightly improves box AP over MobileMamba-B1 in Mask R-CNN and RetinaNet (+0.1/+0.2$\uparrow$), while Mask R-CNN mask AP decreases by 0.1.
With DINOv3 distillation, MobileMambaV2 demonstrates superior performance in both metrics.
For example, MobileMambaV2-B$^{\ddagger}$ achieves 40.9 box AP and 37.5 mask AP with Mask R-CNN, surpassing its supervised MobileMambaV2-B1 by +0.8/+0.7$\uparrow$.
The improvement also extends to RetinaNet, where AP increases from 39.5 to 39.7.
SSDLite likewise benefits from both the architecture update and feature distillation at the two input resolutions in Table~\ref{table:det_coco_ssdlite}.
With similar FLOPs, the distilled SSDLite model achieves 29.9 AP at 512$\times$512, outperforming MobileViTv2-1.25 by +2.1$\uparrow$.

\noindent\textbf{Robotic manipulation.}\label{sec:robotics}
Furthermore, we evaluate MobileMambaV2 for behavior cloning on five Meta-World tasks. We compare frozen backbones at around 5G FLOPs and follow the input resolution settings in Table~\ref{tab:throughput_cls}.
As shown in Table~\ref{tab:metaworld_transfer}, supervised MobileMambaV2-L1 achieves a mean success rate of 80.0, outperforming Swin-T by +0.9$\uparrow$ and VMamba-T by +2.5$\uparrow$.
MobileMambaV2-L1$^{\ddagger}$ achieves a further increase of +5.3$\uparrow$ over its supervised counterpart and +4.5$\uparrow$ over DINOv3-pretrained ConvNeXt-T. This demonstrates the advantage of MobileMambaV2 as a visual backbone for robotic manipulation.

\begin{table}[t!]
\centering
\begin{minipage}[b]{0.488\linewidth}
\centering
\aprilpairedcaption{%
\caption{\textbf{Object detection} and \textbf{instance segmentation} on COCO with Mask R-CNN and RetinaNet.}%
\label{tab:objdet}%
}%
\aprilsaveref{%
\footnotesize
\renewcommand{\arraystretch}{1.04}%
\setlength{\tabcolsep}{4.6pt}%
\resizebox{1.0\linewidth}{!}{%
\begin{tabular}{lccccccc}
\toprule[1.5pt]
\multicolumn{8}{c}{Mask R-CNN} \\
\hline
Backbone & $AP^b$ & $AP^b_{50}$ & $AP^b_{75}$ & $AP^m$ & $AP^m_{50}$ & $AP^m_{75}$ & TP \\
\hline
EfficientNet-B0~\cite{efficientnet} & 31.9 & 51.0 & 34.5 & 29.4 & 47.9 & 31.2 & 16 \\
ResNet-50~\cite{resnet} & 38.0 & 58.6 & 41.4 & 34.4 & 55.1 & 36.7 & 68 \\
FastViT-SA12~\cite{fastvit} & 38.9 & 60.5 & 42.2 & 35.9 & 57.6 & 38.1 & 16 \\
EfficientViT-M4~\cite{efficientvit} & 32.8 & 54.4 & 34.5 & 31.0 & 51.2 & 32.2 & 82 \\
PoolFormer-S12~\cite{metaformer} & 37.3 & 59.0 & 40.1 & 34.6 & 55.8 & 36.9 & 69 \\
EfficientFormer-L1~\cite{efficientformer} & 37.9 & 60.3 & 41.0 & 35.4 & 57.3 & 37.3 & 70 \\
SHViT-S4~\cite{shvit} & 39.0 & 61.2 & 41.9 & 35.9 & 57.9 & 37.9 & 87 \\
EMO-5M~\cite{emo} & 39.3 & 61.7 & 42.4 & 36.4 & 58.4 & 38.7 & 15 \\
MobileMamba-B1 & 40.0 & 61.8 & 43.3 & 36.9 & 58.5 & 39.3 & 85 \\
\rowcolor{aprilblue!15}\mbox{\textbf{MobileMambaV2-B1}} & 40.1 & 61.6 & 43.4 & 36.8 & 58.5 & 39.2 & \textbf{89} \\
\rowcolor{aprilblue!15}\mbox{\textbf{MobileMambaV2-B}$^{\ddagger}$} & \textbf{40.9} & \textbf{62.1} & \textbf{44.3} & \textbf{37.5} & \textbf{59.0} & \textbf{40.0} & \textbf{89} \\
\hline
\multicolumn{8}{c}{RetinaNet} \\
\hline
Backbone & $AP^b$  & $AP^b_{50}$ & $AP^b_{75}$ & $AP^b_{S}$ & $AP^b_{M}$ & $AP^b_{L}$ & TP \\
\hline
MobileNetV3~\cite{mobilenetv3} & 29.9 & 49.3 & 30.8 & 14.9 & 33.3 & 41.1 & 84 \\
EfficientViT-M4~\cite{efficientvit} & 32.7 & 52.2 & 34.1 & 17.6 & 35.3 & 46.0 & 103 \\
PVTv2-B0~\cite{pvtv2} & 37.2 & 57.2 & 39.5 & 23.1 & 40.4 & 49.7 & 57 \\
MobileFormer-508M~\cite{mobileformer} & 38.0 & 58.3 & 40.3 & 22.9 & 41.2 & 49.7 & 61 \\
EdgeViT-XXS~\cite{edgevits} & 38.7 & 59.0 & 41.0 & 22.4 & 42.0 & 51.6 & 58 \\
SHViT-S4~\cite{shvit} & 38.8 & 59.8 & 41.1 & 22.0 & 42.4 & 52.7 & \textbf{127} \\
EMO-5M~\cite{emo} & 38.9 & 59.8 & 41.0 & \textbf{23.8} & 42.2 & 51.7 & 58 \\
EfficientVMamba-T~\cite{efficientvmamba} & 37.5 & 57.8 & 39.6 & 22.6 & 40.7 & 49.1 & 52 \\
MobileMamba-B1 & 39.3 & 59.7 & 41.6 & 21.4 & \textbf{43.3} & \textbf{54.3} & 116 \\
\rowcolor{aprilblue!15}\mbox{\textbf{MobileMambaV2-B1}} & 39.5 & \textbf{59.9} & 42.1 & 21.8 & 43.0 & 53.4 & 126 \\
\rowcolor{aprilblue!15}\mbox{\textbf{MobileMambaV2-B}$^{\ddagger}$} & \textbf{39.7} & \textbf{59.9} & \textbf{42.3} & 21.9 & 42.8 & 54.1 & 126 \\
\bottomrule[1.5pt]
\end{tabular}%
}%
}%
\usebox{\aprilboxref}%
\end{minipage}\hfill
\begin{minipage}[b]{0.488\linewidth}
\centering
\aprilpairedcaption{%
\caption{\textbf{Robotic manipulation} on Meta-World. $^{\ddagger}$: DINOv3-pretrained~\cite{dinov3} or distilled.}%
\label{tab:metaworld_transfer}%
}%
\sbox{\aprilboxtmp}{\raisebox{\depth}{%
\footnotesize
\renewcommand{\arraystretch}{1.22}%
\setlength{\tabcolsep}{3.0pt}%
\resizebox{1.0\linewidth}{!}{%
\begin{tabular}{lcccccc}
\toprule[1.5pt]
Model & \makecell[c]{Bin-\\picking} & Assembly & \makecell[c]{Button-\\press} & \makecell[c]{Drawer-\\open} & Hammer & Mean \\
\hline
ConvNeXt-T~\cite{convnext2022} & 41.6 & \underline{98.0} & 76.0 & 86.8 & 74.8 & 75.4 \\
ConvNeXt-T$^{\ddagger}$ & 52.8 & 94.0 & 78.0 & \textbf{96.0} & \underline{83.2} & \underline{80.8} \\
Swin-T~\cite{swin} & 54.4 & 97.6 & \underline{81.2} & 90.0 & 72.4 & 79.1 \\
VMamba-T~\cite{vmamba} & \underline{58.4} & 96.8 & 68.4 & 90.8 & 73.2 & 77.5 \\
\hline
\rowcolor{aprilblue!15}\textbf{MobileMambaV2-L1} & 53.6 & \textbf{98.8} & 77.6 & \textbf{96.0} & 74.0 & 80.0 \\
\rowcolor{aprilblue!15}\textbf{MobileMambaV2-L1}$^{\ddagger}$ & \textbf{61.6} & 97.6 & \textbf{88.4} & \underline{94.0} & \textbf{84.8} & \textbf{85.3} \\
\bottomrule[1.5pt]
\end{tabular}%
}}}%
\setlength{\aprilcurht}{\ht\aprilboxtmp}%
\usebox{\aprilboxtmp}\par\vspace{6.5pt}\nointerlineskip
\aprilpairedcaption{%
\caption{\textbf{ImageNet-1K k-NN classification} with frozen backbones at 256$\times$256 and 512$\times$512.}%
\label{tab:audit_knn}%
}%
\footnotesize
\renewcommand{\arraystretch}{1.12}%
% \setlength{\tabcolsep}{11.7pt}%
% \aprilisomatch{\dimexpr\ht\aprilboxref-\aprilcurht-33.0pt\relax}{10}{%
% \begin{tabular}{@{}lccccc@{}}
% \toprule[1.5pt]
% \multirow{2}{*}{Backbone} & Params & \multicolumn{2}{c}{k-NN Top-1} & \multicolumn{2}{c}{TP (img/s)} \\

\setlength{\tabcolsep}{3.2pt}%
\aprilisomatch{\dimexpr\ht\aprilboxref-\aprilcurht-33.0pt\relax}{10}{%
\begin{tabular}{l<{\hspace{8.5pt}}*{4}{>{\hspace{8.5pt}}c<{\hspace{8.5pt}}}>{\hspace{8.5pt}}c}
\toprule[1.5pt]
\multirow{2}{*}{Backbone} & Params & \multicolumn{2}{c}{k-NN Top-1} & \multicolumn{2}{>{\hspace{8.5pt}}c}{TP (img/s)} \\

\cmidrule(lr){3-4}\cmidrule(l){5-6}
  & (M) & 256 & 512 & 256 & 512 \\
\hline
ConvNeXt-T$^{\ddagger}$~\cite{dinov3} & 27.8 & 76.0 & 74.4 & 973 & 245 \\
ConvNeXt-S$^{\ddagger}$ & 49.5 & 80.6 & 79.8 & 556 & 140 \\
ConvNeXt-B$^{\ddagger}$ & 87.6 & 81.9 & 81.2 & 356 & 90 \\
ConvNeXt-L$^{\ddagger}$ & 196.2 & 82.5 & 82.5 & 176 & 44 \\
\hline
\rowcolor{aprilblue!15}\textbf{MobileMambaV2-B}$^{\ddagger}$ & 17.4 & 78.6 & 79.2 & 5695 & 1669 \\
\rowcolor{aprilblue!15}\textbf{MobileMambaV2-L1}$^{\ddagger}$ & 31.6 & 80.2 & 80.9 & 4155 & 1213 \\
\rowcolor{aprilblue!15}\textbf{MobileMambaV2-L2}$^{\ddagger}$ & 59.8 & 81.8 & 82.3 & 2304 & 681 \\
\rowcolor{aprilblue!15}\textbf{MobileMambaV2-L3}$^{\ddagger}$ & 132.2 & 82.9 & 82.9 & 1356 & 409 \\
\bottomrule[1.5pt]
\end{tabular}%
}%
\end{minipage}

% Keep Tables 7--10 and Figure 6 together as one two-row float.
\par\vspace{9pt}\noindent
\centering
\aprilsaveref{%
\begin{minipage}[b]{0.488\linewidth}
\centering
\raisebox{\depth}{\includegraphics[width=\linewidth]{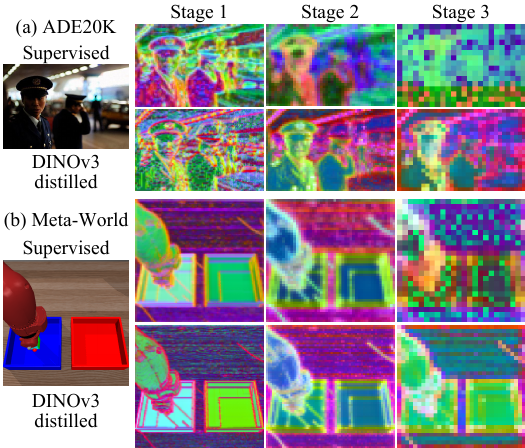}}\par
\vspace{4pt}\nointerlineskip
\captionsetup{type=figure,aboveskip=0pt,belowskip=0pt}%
\caption{\textbf{PCA visualization.} The feature maps of the DINOv3-distilled model remain sharp at lower resolutions.}%
\label{fig:dense_features_stages}%
\end{minipage}%
}%
\sbox{\aprilboxcap}{\raisebox{\depth}{%
\begin{minipage}[b]{0.488\linewidth}
\captionsetup{type=table,aboveskip=0pt,belowskip=0pt}%
\caption{\textbf{Global operators and scan directions} on ImageNet-1K. All S6 variants are evaluated under identical channel configurations.}%
\label{tab:scan_direction}%
\end{minipage}%
}}%
\usebox{\aprilboxref}\hfill
\begin{minipage}[b]{0.488\linewidth}
\centering
\usebox{\aprilboxcap}\par
\vspace{4pt}\nointerlineskip
\renewcommand{\arraystretch}{1.65}%
\setlength{\tabcolsep}{3pt}%
\resizebox{1.0\linewidth}{\dimexpr\ht\aprilboxref-\ht\aprilboxcap-4pt\relax}{\raisebox{\depth}{%
\begin{tabular}{lccccc}
\toprule[1.5pt]
Global operator & Directions & FLOPs (M) & Params (M) & Top-1 & TP (img/s) \\
\hline
 & 1 & 647 & 15.1 & 77.9 & 10,603 \\
\multirow{-2}{*}{Mamba1~\cite{mamba}} & 2 & 655 & 15.2 & 78.2 & 9,434 \\
\rowcolor{aprilblue!15} & 1 & 650 & 15.1 & 78.0 & 10,478 \\
\rowcolor{aprilblue!15}\multirow{-2}{*}{\textbf{Mamba2~\cite{mamba2}}} & 2 & 665 & 15.3 & 78.2 & 9,578 \\
 & 1 & 620 & 14.2 & 77.9 & 10,926 \\
\multirow{-2}{*}{Mamba3~\cite{mamba3}} & 2 & 624 & 14.3 & 78.1 & 8,567 \\
 & 1 & 609 & 14.6 & 77.2 & 10,181 \\
\multirow{-2}{*}{RWKV6~\cite{rwkv6}} & 2 & 664 & 16.2 & 77.2 & 7,985 \\
 & 1 & 584 & 14.5 & 77.1 & 9,551 \\
\multirow{-2}{*}{RWKV7~\cite{rwkv7}} & 2 & 614 & 16.0 & 77.0 & 7,195 \\
 & 1 & 599 & 14.7 & 77.7 & 11,072 \\
\multirow{-2}{*}{Gated DeltaNet~\cite{yang2025gated}} & 2 & 643 & 16.4 & 77.9 & 9,039 \\
\bottomrule[1.5pt]
\end{tabular}%
}}%
\end{minipage}
\end{table}

\subsection{Representation Distillation}\label{sec:dino_results}\label{sec:audited_results}
\noindent\textbf{k-NN classification.}
Following DINO~\cite{dino}, we evaluate the quality of features on ImageNet-1K with a weighted nearest neighbor classifier.

For an $\ell_2$-normalized validation feature $\mathbf{z}$, the predicted class is
\begin{equation}
\hat{y}
=
\arg\max_c
\sum_{i\in\mathcal{N}_k(\mathbf{z})}
\exp\!\left(\frac{\mathbf{z}^{\top}\mathbf{z}_i}{\tau}\right)
\mathbf{1}[y_i=c],
\label{eq:knn_eval}
\end{equation}
where $\mathcal{N}_k(\mathbf{z})$ indexes the $k$ nearest training features under cosine similarity, and $\mathbf{z}_i$ and $y_i$ denote the normalized feature and class label of neighbor $i$.
We set $k$ to 20 and the temperature $\tau$ to 0.07.
For comparison, we use the official DINOv3-pretrained ConvNeXt checkpoints~\cite{dinov3}.
At 256$\times$256, the distilled B and L3 models outperform their ConvNeXt counterparts, but L1 and L2 trail ConvNeXt-S and ConvNeXt-B by 0.4 and 0.1 points, respectively.
Increasing the evaluation resolution to 512$\times$512 improves the k-NN accuracy of B, L1, and L2, while L3 maintains 82.9 Top-1.
At this resolution, the distilled MobileMambaV2 models outperform their ConvNeXt counterparts across all four scales with fewer backbone parameters and higher throughput, as shown in Table~\ref{tab:audit_knn}.
For example, MobileMambaV2-L2/L3$^{\ddagger}$ achieve 82.3/82.9 Top-1, surpassing DINOv3-pretrained ConvNeXt-B/L by +1.1/+0.4$\uparrow$.

\noindent\textbf{PCA visualization.}
Fig.~\ref{fig:dense_features_stages} presents PCA projections of MobileMambaV2 features across the three backbone stages. While object boundaries are visible in the early stages of both models, the distilled model retains clearer spatial structure in the final stage. This improved feature quality is consistent with the downstream gains from feature distillation.

\subsection{Ablation Studies}\label{sec:ablation}

\noindent\textbf{Incremental design.}\label{sec:design_comparison_notes}
Fig.~\ref{fig:v2_design_trajectory} illustrates the process of deriving MobileMambaV2-S6 from MobileMamba-S6 through incremental experiments.
As S6 replaces depthwise convolution with window attention, throughput decreases from 9,896 to 9,434 while the Top-1 gain is a modest +0.17$\uparrow$. After moving the Stage 3 global channels to the local branch, increasing the Mamba2 state dimension from 16 to 64 raises Top-1 from 78.11 to 78.31. Allocating more Stage 2 channels to local attention then reduces FLOPs from 726M to 706M with only a 0.02-point change in Top-1. Due to the Fast Haar Transform and SSD Kernel Fusion, S6 is faster than the unoptimized model. The resulting MobileMambaV2-S6 improves Top-1 by +0.29$\uparrow$ and throughput by +7.2\%$\uparrow$ over MobileMamba-S6.

\noindent\textbf{Global operators.}
Table~\ref{tab:scan_direction} details the comparison of six global operators for MRFFI2 under unidirectional and bidirectional settings.
Adding a reverse scan improves Top-1 by +0.2 to +0.3$\uparrow$ for the Mamba variants and Gated DeltaNet.
However, this change does not improve RWKV6 or RWKV7 and instead reduces their throughput by more than 20\%.
Among the bidirectional operators, Mamba2 matches Mamba1 at 78.2 Top-1 while increasing throughput from 9,434 to 9,578 images/s.
Although Mamba3 uses fewer FLOPs than Mamba2, it runs more slowly at 8,567 images/s and achieves a lower Top-1 of 78.1.
Considering both accuracy and throughput, we adopt bidirectional Mamba2 for global interaction.

\begin{table}[t!]
\centering
\aprilsaveref{%
\footnotesize
\renewcommand{\arraystretch}{1.12}%
\setlength{\tabcolsep}{8.2pt}%
\resizebox{.510\textwidth}{!}{%
\begin{tabular}{lccccc}
\toprule[1.5pt]
 & \multicolumn{2}{c}{k-NN Top-1} & DeepLabV3 & \multicolumn{2}{c}{Mask R-CNN} \\
\cmidrule(lr){2-3}\cmidrule(lr){4-4}\cmidrule(l){5-6}
Setting & $256^2$ & $512^2$ & mIoU & Box AP & Mask AP \\
\hline
\multicolumn{6}{l}{\textit{(a) Teacher}} \\
\rowcolor{aprilblue!15}ViT-L/16  & 71.2 & 79.5 & 37.9 & 40.8 & 37.3 \\
ViT-H+/16 & 67.6 & 79.0 & 37.2 & 40.5 & 36.9 \\
\hline
\multicolumn{6}{l}{\textit{(b) Training resolution}} \\
$512^2$ & 71.2 & 79.5 & 37.9 & 40.8 & 37.3 \\
\rowcolor{aprilblue!15}$256^2 / 512^2$ & 78.6 & 79.2 & 37.8 & 40.9 & 37.5 \\
\hline
\multicolumn{6}{l}{\textit{(c) Loss}} \\
Image & 78.6 & 79.0 & 35.4 & 39.4 & 36.1 \\
Patch & 74.8 & 75.7 & 36.9 & 40.1 & 36.6 \\
\rowcolor{aprilblue!15}Image + patch & 78.6 & 79.2 & 37.8 & 40.9 & 37.5 \\
\bottomrule[1.5pt]
\end{tabular}%
}%
}%
\begin{minipage}[b]{.205\textwidth}
\centering
\aprilpairedcaption[34pt]{%
\caption{\textbf{DropPath rates} for MobileMamba-B1.}%
\label{tab:drop_path_b1}%
}%
\resizebox{1.0\linewidth}{\ht\aprilboxref}{\raisebox{\depth}{%
\footnotesize
\renewcommand{\arraystretch}{2.22}%
\setlength{\tabcolsep}{18.5pt}%
\begin{tabular}{cc}
\toprule[1.5pt]
Rate & Top-1 \\
\hline
0.00 & 79.7 \\
\rowcolor{aprilblue!15}0.03 & 79.9 \\
0.05 & 79.8 \\
0.07 & 79.8 \\
0.10 & 79.8 \\
\bottomrule[1.5pt]
\end{tabular}%
}}%
\end{minipage}\hfill
\begin{minipage}[b]{.250\textwidth}
\centering
\aprilpairedcaption[34pt]{%
\caption{\textbf{DropPath rates} for the MobileMambaV2 L-series.}%
\label{tab:drop_path}%
}%
\resizebox{1.0\linewidth}{\ht\aprilboxref}{\raisebox{\depth}{%
\footnotesize
\renewcommand{\arraystretch}{1.26}%
\setlength{\tabcolsep}{13.2pt}%
\begin{tabular}{lcc}
\toprule[1.5pt]
Model & Rate & Top-1 \\
\hline
\textbf{L1} & 0.03 & 82.4 \\
 & 0.15 & 82.7 \\
\rowcolor{aprilblue!15} & 0.20 & 82.8 \\
 & 0.25 & 82.6 \\
\hline
\textbf{L2} & 0.20 & 83.5 \\
\rowcolor{aprilblue!15} & 0.25 & 83.6 \\
 & 0.30 & 83.3 \\
\hline
\textbf{L3} & 0.25 & 84.2 \\
\rowcolor{aprilblue!15} & 0.30 & 84.4 \\
 & 0.35 & 84.3 \\
\bottomrule[1.5pt]
\end{tabular}%
}}%
\end{minipage}\hfill
\begin{minipage}[b]{.510\textwidth}
\centering
\aprilpairedcaption[34pt]{%
\caption{\textbf{Distillation ablations} for MobileMambaV2-B across teacher, resolution, and loss.}%
\label{tab:distill_ablations}%
}%
\usebox{\aprilboxref}%
\end{minipage}
\end{table}

\noindent\textbf{Scaling configurations.}
First, we examine the depth allocations in Table~\ref{tab:scaling_history_small}.
ConvNeXt and Swin Transformer~\cite{convnext2022,swin} allocate additional depth to Stage~3, which has the same downsampling ratio as our Stage~1.
At approximately 5G FLOPs, however, allocating more blocks to Stage~2 rather than Stage~1 improves Top-1 by +0.2$\uparrow$ and provides higher throughput with the same channel widths and 256$\times$256 inputs.
Nevertheless, the results at this budget favor adjusting width and input resolution while retaining the B1 stage depths.
B4 reaches 82.7 Top-1 by scaling only the input resolution to 512$\times$512.
L1 matches this accuracy with wider channels and 384$\times$384 inputs, increasing throughput from 1,667 to 2,020 img/s.
The balance between depth and width also changes with the computational budget.
At approximately 9G FLOPs, joint depth and width scaling allows L2 to improve over the width-only configuration by +0.7$\uparrow$ in Top-1.
However, allocating more capacity to depth via a narrower configuration with eleven Stage~2 blocks yields no further gains, reducing Top-1 from 83.6 to 83.4 and lowering throughput.
A similar result occurs at approximately 34G FLOPs, where L3 matches the deeper configuration at 84.3 Top-1 with fewer FLOPs and higher throughput.
We therefore scale L1 through width and input resolution while retaining the B1 stage depths.
Relative to B1, L2 and L3 jointly increase width and depth, with most of the added blocks allocated to Stage~2.

\begin{table}[t!]
\centering
\caption{\textbf{Scaling configurations} at different computational budgets.}
\vspace{-0.2cm}
\label{tab:scaling_history_small}\label{tab:scaling_history_large}
\footnotesize
\renewcommand{\arraystretch}{1.05}
\setlength{\tabcolsep}{16.5pt}
\resizebox{1.0\linewidth}{!}{%
\begin{tabular}{lccccccc}
\toprule[1.5pt]
Config. & Depth & Channels & Input & Params (M) & FLOPs (G) & TP (img/s) & Top-1 \\
\hline
\multicolumn{8}{l}{\textit{$\sim 5$G FLOPs}} \\
Width & 2/3/2 & 416/784/936 & 256 & 74.0 & 4.9 & 2782 & 82.3 \\
Resolution (B4) & 2/3/2 & 200/376/448 & 512 & 17.8 & 4.9 & 1667 & 82.7 \\
Stage 1 & 6/3/2 & 320/608/736 & 256 & 51.9 & 4.7 & 2145 & 82.3 \\
Stage 2 & 2/9/2 & 320/608/736 & 256 & 72.6 & 4.8 & 2403 & 82.5 \\
Joint A & 3/4/3 & 240/448/536 & 384 & 31.9 & 4.9 & 1783 & 82.6 \\
\rowcolor{aprilblue!15}\textbf{Joint B (L1)} & 2/3/2 & 272/512/608 & 384 & 32.2 & 4.9 & 2020 & 82.7 \\
\hline
\multicolumn{8}{l}{\textit{$\sim 9$G FLOPs}} \\
Width & 2/3/2 & 376/712/848 & 384 & 61.3 & 9.1 & 1387 & 82.9 \\
Stage 2 & 2/7/2 & 320/608/736 & 384 & 63.4 & 9.3 & 1253 & 83.3 \\
Joint A & 4/6/4 & 296/536/640 & 384 & 59.5 & 9.2 & 1039 & 83.5 \\
Joint B & 3/11/3 & 264/496/592 & 384 & 60.3 & 9.1 & 1036 & 83.4 \\
\rowcolor{aprilblue!15}\textbf{Joint C (L2)} & 3/7/3 & 300/560/664 & 384 & 60.4 & 9.1 & 1117 & 83.6 \\
Lower resolution & 3/7/3 & 456/848/1008 & 256 & 136.1 & 9.0 & 1534 & 82.9 \\
\hline
\multicolumn{8}{l}{\textit{$\sim 34$G FLOPs}} \\
Joint A & 4/10/4 & 400/736/896 & 512 & 136.5 & 35.9 & 387 & 84.3 \\
\rowcolor{aprilblue!15}\textbf{Joint B (L3)} & 4/8/4 & 400/768/928 & 512 & 132.9 & 34.2 & 409 & 84.3 \\
Lower resolution & 4/8/4 & 544/1032/1248 & 384 & 237.6 & 34.2 & 467 & 84.1 \\
\bottomrule[1.5pt]
\end{tabular}%
}
\end{table}

\noindent\textbf{DropPath.}
Following the conference version~\cite{mobilemamba}, we do not use DropPath for MobileMambaV2-T2, T4, and S6 due to their shallow depth.
For MobileMamba-B1, a rate of 0.03 gives the best result in Table~\ref{tab:drop_path_b1}, improving Top-1 from 79.7 to 79.9.
We use this rate as the starting point when scaling to larger models and examine higher rates in Table~\ref{tab:drop_path}.
For example, increasing the rate from 0.03 to 0.20 improves L1's Top-1 by +0.4$\uparrow$.
L1, L2, and L3 achieve their best results at rates of 0.20, 0.25, and 0.30, respectively, while further increases reduce accuracy.

\noindent\textbf{Choice of distillation teacher.}
We compare DINOv3 ViT-L/16 and ViT-H+/16 as teachers for MobileMambaV2-B in Table~\ref{tab:distill_ablations}(a).
The student distilled from ViT-L/16 achieves higher k-NN accuracy at both evaluation resolutions, and the advantage extends to detection and segmentation.
Although ViT-H+/16 has greater capacity, it does not provide better transfer under our distillation setting.
We therefore select ViT-L/16 for the remaining experiments.

\noindent\textbf{Distillation resolution.}
We investigate the effect of training resolution on feature distillation.
Training only at 512$\times$512 leads to a substantial drop in k-NN accuracy when evaluated at 256$\times$256, as shown in Table~\ref{tab:distill_ablations}(b).
With mixed-resolution training, we improve k-NN accuracy at 256$\times$256, while high-resolution and downstream performance remain comparable.
Moreover, mixing the two resolutions in a 2:1 ratio reduces the training time by about 39\%.
We therefore adopt this faster mixed-resolution training strategy.

\noindent\textbf{Image and patch losses.}
Table~\ref{tab:distill_ablations}(c) compares image-level and patch-level supervision.
When used alone, image-level supervision gives higher k-NN accuracy, while patch-level supervision performs better on detection and segmentation.
Adding patch-level supervision to the image-level objective improves DeepLabV3 mIoU by +2.4$\uparrow$ and Mask R-CNN box and mask AP by +1.5/+1.4$\uparrow$.
The combined objective also preserves k-NN performance, retaining 78.6 Top-1 at 256$\times$256 and improving the 512 resolution result from 79.0 to 79.2.

\newsavebox{\predictionimagebox}
\begin{figure}[t!]
\centering
\sbox{\predictionimagebox}{\includegraphics[width=0.488\linewidth]{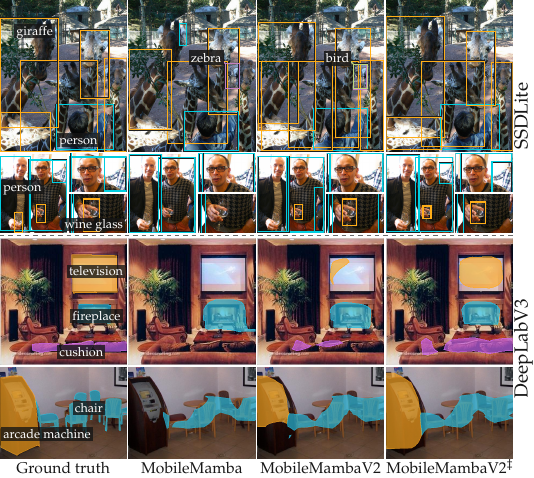}}
\begin{minipage}[t]{0.488\linewidth}
\vspace{0pt}
\centering
\usebox{\predictionimagebox}
\caption{\textbf{Qualitative comparisons} of MobileMamba and MobileMambaV2 on SSDLite and DeepLabV3.}
\label{fig:qual_predictions}
\end{minipage}\hfill
\begin{minipage}[t]{0.488\linewidth}
\vspace{0pt}
\centering
\includegraphics[width=\linewidth,height=\ht\predictionimagebox]{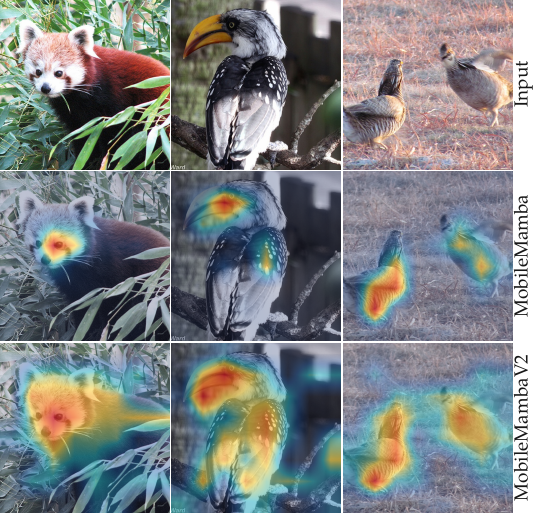}
\caption{\textbf{Grad-CAM on ImageNet.} MobileMambaV2 highlights more complete object regions than MobileMamba.}
\label{fig:multi_cam}
\end{minipage}
\end{figure}

\subsection{Visual Comparison of MobileMamba V1 and V2}\label{sec:visual_analysis}

\noindent\textbf{Downstream predictions.}
Fig.~\ref{fig:qual_predictions} presents qualitative comparisons using SSDLite and DeepLabV3.
The DINOv3-distilled model localizes small objects more accurately than the supervised models.
For segmentation, MobileMambaV2 recovers regions missed by MobileMamba, and distillation further improves object coverage.

\noindent\textbf{Class activation maps.}
MobileMambaV2 produces Grad-CAM~\cite{selvaraju2017gradcam} maps that cover the target objects more completely, as shown in Fig.~\ref{fig:multi_cam}.
The responses also extend across multiple instances, whereas MobileMamba mainly highlights local discriminative parts.

%% file: sec/5_conclusion.tex
\section{Conclusion}\label{section:con}

This work revisits efficient visual backbone design through the organization of local and global feature interaction within a three-stage hierarchy.
We develop MRFFI2 and the MobileMambaV2 family by evaluating operator choices and channel allocation in terms of both recognition accuracy and inference speed.
Our scaling experiments show that the preferred balance of depth, width, and input resolution changes with the computational budget.
DINOv3 distillation further highlights the complementary roles of image-level and patch-level supervision in learning transferable features.
Together, these studies provide practical insights into building efficient backbones across model scales and visual tasks.

\noindent\textbf{Limitations and future work.}
Although the L-series remains competitive at larger scales, our experiments show diminishing returns in accuracy when scaling beyond 9G FLOPs.
The current implementation also has higher edge latency than some CNN and Transformer baselines despite its favorable throughput on server GPUs.
Future work will revisit capacity allocation and hierarchical design at larger scales, and improve operator implementations for low-latency edge inference.